\PassOptionsToPackage{table}{xcolor}
\documentclass[conference]{IEEEtran}
\IEEEoverridecommandlockouts
\usepackage{cite}
\usepackage{url}

\usepackage{amsmath,amsfonts}
\usepackage{graphicx}
\usepackage{textcomp}
\usepackage{xcolor}
\usepackage{setspace}
\usepackage{booktabs}
\usepackage{xspace}
\usepackage{pifont}
\usepackage{enumitem}
\usepackage{multirow}
\usepackage{tabularx}
\usepackage{makecell}
\newcolumntype{Y}{>{\centering\arraybackslash}X}

\newtheorem{proof}{Proof}

\newcommand{\squishlist}{
 \begin{list}{$\bullet$}
  { \setlength{\itemsep}{1pt}
   \setlength{\parsep}{1pt}
   \setlength{\topsep}{2.5pt}
   \setlength{\partopsep}{0.5pt}
   \setlength{\leftmargin}{1em}
   \setlength{\labelwidth}{1em}
   \setlength{\labelsep}{0.6em}
  }
 }
 \newcommand{\squishend}{
 \end{list}
}

\newcommand{\stitle}[1]{\vspace*{0.4em}\noindent{\bf #1\/}}
\newcommand{\method}{\textsc{SkillTide}\xspace}
\newcommand{\query}[1]{{\fontfamily{lmss}\selectfont ``#1''}}
\newcommand{\summ}[1]{{\fontfamily{lmss}\selectfont ``#1''}}

\begin{document}

\title{\textsc{SkillTide}: Managing the Tencent Machine Learning Platform Agent with Evolving Skills}

\author{%
\parbox{\textwidth}{\centering
Xiaokai Zhou$^{1,2}$\thanks{This work was done during Xiaokai Zhou's internship at Tencent.}, Qihang He$^{2}$,  Keyao Ding$^{2}$, Zhongtao He$^{2}$, Yiwu Ren$^{2}$, Xirui Li$^{2}$, \newline Yang Li$^{2}$, Peng Chen$^{2}$, James Cheng$^{4}$, Xiao Yan$^{1}$, Jiawei Jiang$^{1,3}$\newline
$^{1}$Wuhan University \qquad $^{2}$TEG, Tencent Inc. \qquad $^{3}$ Central China Normal University \newline $^{4}$ The Chinese University of Hong Kong \newline
{\{xiaokaizhou, yanxiaosunny, jiawei.jiang\}@whu.edu.cn,  \quad jcheng@cse.cuhk.edu.hk \newline \{cheesehe, kayoding, zhongtaohe, yvesren, waynexrli, thomasyngli, pengchen\}@tencent.com}}%
}

\maketitle

\begin{abstract}
At Tencent, a large language model (LLM) agent automates training, evaluation, and deployment workflows on an enterprise machine learning (ML) platform.
Its skills encode reusable task procedures, which must continually adapt to evolving tools, resources, and user requirements in production.
Existing skill optimization methods assume clean task cases, directly actionable feedback, and a fixed evaluation set, none of which production provides.
In this paper, we present \method, which manages this platform agent by evolving its skills from production feedback.
To address fragmented and unlabeled feedback, we use evidence-based case construction, which recovers task boundaries from multi-turn sessions and judges task completion from the execution records that confirm the requested outcome.
To address unscoped skill edits, we use governed skill evolution, which standardizes skill structure, attributes each discrepancy to its cause, and applies localized corrections to skill specifications and code.
These corrections jointly optimize task completion and execution efficiency, repairing failures and removing redundant operations.
To address evaluation sets that decay and cannot be replayed, we use continual evaluation, which replays read-only tasks against refreshed resources, simulates state-changing tasks from execution history, and checks regressions against historical behavior.
Post-release executions then supply cases for the next round, forming a data flywheel.
In a six-month deployment serving $1{,}277$ monthly active users across $30$ teams, tasks with skill-related deficiencies fall from $15.29\%$ to $3.05\%$ over the latest three months.
Over the same period, the share of tasks handled without any deficiency rises from $68.75\%$ to $89.19\%$ within six weeks and stays above $87\%$.
In a one-week comparison involving ten engineers, \method reduces mean repair effort by $89.8\%$, with production-confirmed repair rates above $97\%$.
\end{abstract}

\section{Introduction}
\label{sec:introduction}

Foundation models~\cite{openai2024gpt4technicalreport} have become core production infrastructure, and their development now runs as a continuous industrial pipeline~\cite{baylor2017tfx,zaharia2018mlflow,xin2021production}.
At Tencent, an enterprise machine learning (ML) platform runs this pipeline, including training, evaluation, and inference.
It manages over a million GPUs and powers the development of large language models (LLMs) such as the Hunyuan series~\cite{hunyuan2026a13b}, which serve products including WorkBuddy and Tencent Yuanbao.
Thousands of engineers share this platform daily, and a single workflow spans data processing, job submission, resource allocation, metric monitoring, and service deployment across heterogeneous tools and continually changing resource states.

\begin{figure}[!t]
    \centering
    \includegraphics[width=0.99\linewidth]{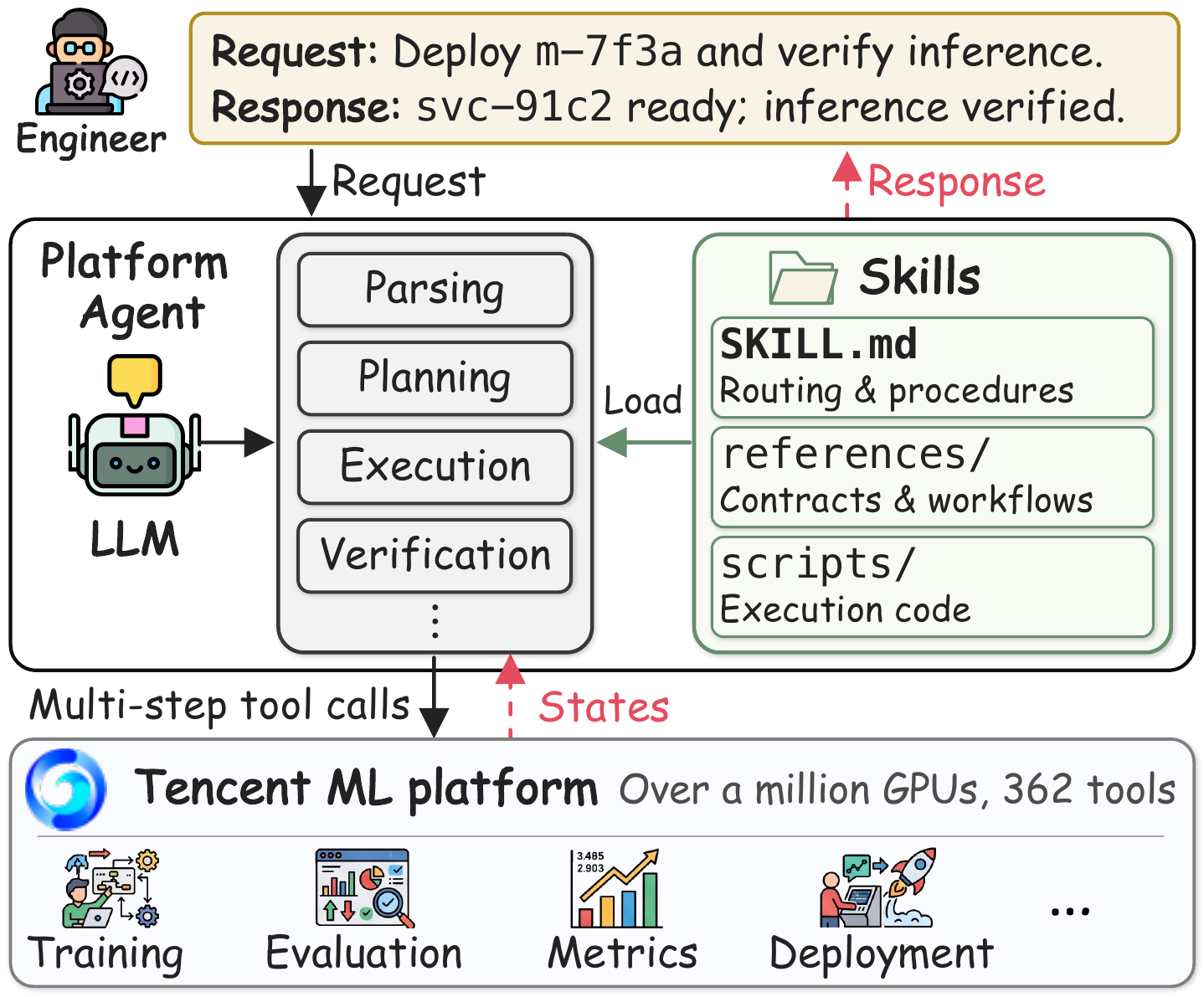}
    \caption{The platform agent. An LLM interprets each request and draws on skills to execute multi-step operations on the Tencent ML platform.}
    \label{fig:platform-agent}
\end{figure}

To streamline these workflows, we build the platform agent, which executes platform tasks from natural-language requests. As shown in Fig.~\ref{fig:platform-agent}, the agent uses an LLM to understand requests, plan workflows, and invoke platform capabilities~\cite{yao2023react,patil2023gorillalargelanguagemodel,qin2023toolllmfacilitatinglargelanguage,shen2026siriushelper}.
For example, given a request to deploy model \texttt{m-7f3a} and verify inference, the agent calls deployment tools over multiple steps, checks the returned states, and reports that service \texttt{svc-91c2} is ready.
Engineers thus launch training jobs, query metrics, evaluate checkpoints, and deploy services through a single conversation.
Skills serve as the agent's operational knowledge, encoding tool use, task procedures, and platform conventions such as resource selection and parameter contracts.
Skills fit ML platforms well, since operational knowledge is procedural, owned by the teams that build each tool, and revised as the platform evolves.
Moreover, tool teams author skills as versioned file packages~\cite{anthropic2026agentskills}, which load on demand for each task and take effect upon release.
The agent has run in production for over six months, serving $1{,}277$ monthly active users across $30$ business teams and handling over $1{,}000$ task requests daily through $20$ skills and $362$ tools.

However, production on the platform evolves faster than the skills that describe it.
Tools, interfaces, resources, and user requirements change continually, and real requests keep surfacing routing decisions, parameter requirements, and recovery procedures that deployed skills do not yet encode.
In the first month after launch, the skill layer caused $68\%$ of agent failures, more than any other layer.
Skill revision thus targets the dominant source of failures with the foundation model unchanged.
This leads us to ask:
\begin{quote}
    \textit{How can we turn continually arriving production evidence into verified revisions of the skill layer?}
\end{quote}

Manual maintenance is costly and error-prone~\cite{sculley2015hidden,shankar2022observability}.
Engineers must inspect long conversations and tool traces, reconstruct task context, locate the responsible component, edit shared instructions, and validate each revision against existing behavior.
Our interviews show that repairing one issue takes a median of $1.5$ engineer-hours, from issue identification to a validated release.
LLM-based skill optimization promises to automate this cycle.
Existing methods extract reusable instructions or executable skills from task trajectories, refine them with execution feedback, and manage the resulting skill library across versions~\cite{wang2023voyageropenendedembodiedagent,zhao2024expelllmagentsexperiential,chen2024automanual,wang2024agentworkflowmemory,ge2026skillforge,pu2026skillops,zhu2026trackrl,yang2026skillopt,wang2026skillgrad,liu2026skillforgecloud,chen2026teletune}.
However, these methods presuppose three conditions: cases with clear task boundaries and outcomes, feedback that maps directly to skill updates, and a fixed evaluation set for repeated comparison.
Production on the platform provides none of these conditions.
Task evidence is scattered across multi-turn conversations and tool traces, a failure may call for a skill edit or a new platform capability, and evolving resources and stateful operations invalidate repeated evaluation.
Applying existing optimization methods to production thus raises three challenges.

\stitle{(1) Production evidence is fragmented and unlabeled.}
Production logs are organized as sessions, whereas skill repair needs task-level cases.
A session averages $36$ turns and $285$K tokens, while a failed task often spans only $3$ of these turns.
Feeding the full session thus buries the failure in noise, whereas isolating single turns loses the resources and results created earlier.
Moreover, sessions carry no outcome labels, and agent replies cannot supply them: the agent reports success in $87\%$ of failed tasks.
For example, a returned service identifier confirms submission, whereas the requested region and inference remain unchecked.

\stitle{(2) Skill edits are underdetermined and conflicting.}
Production evidence rarely determines where a skill edit belongs.
Skills authored by different teams follow different layouts, so the same parameter contract may sit in an entry file, an API document, or a YAML specification.
A failure may also call for a skill edit or for platform engineering: a missing parameter is fixed in a skill, whereas an unavailable interface needs a new capability.
Moreover, edits conflict across objectives.
A fix that adds a verification call restores completion but costs extra calls, whereas removing a repeated lookup saves calls but may drop a check that a later step relies on.
An edit that repairs one task can also break other tasks that share its rules.

\stitle{(3) Evaluation sets are neither durable nor replayable.}
Production resources change between rounds, and in a sample of $50$ production cases, $22\%$ reference services, jobs, or models that no longer exist.
Replay is unsafe for the $18\%$ of sampled cases that write persistent state, since repeating a deployment may create duplicate services or overwrite configurations.
Repairs also change which failures are observable: a failed prerequisite blocks later stages, whose problems surface only after the repair.
A fixed evaluation set thus misses both stale cases and the failures that each new skill version exposes.

\begin{figure}[!t]
    \centering
    \includegraphics[width=0.99\linewidth]{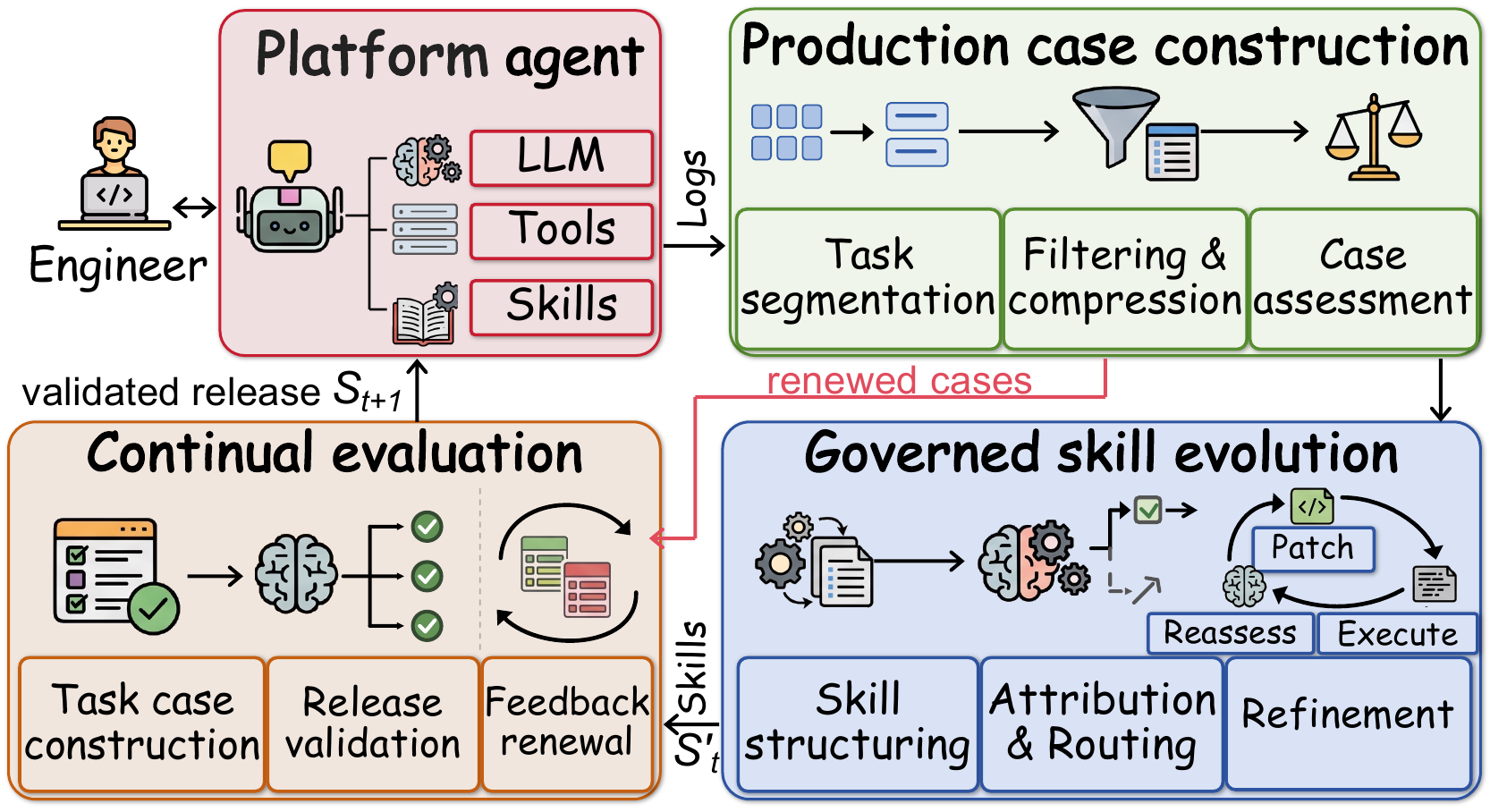}
    \caption{Overview of \method. Each round constructs task cases from production logs, evolves skills from these cases, and validates the candidate before release; the released skills then generate new logs for the next round.}
    \label{fig:framework}
\end{figure}

To address these challenges, we present \method, which evolves the skills of the platform agent through a production data flywheel, as shown in Fig.~\ref{fig:framework}.
\textbf{To address Challenge (1)}, we construct task-level cases from sessions.
We recover task boundaries from extracted operations and summarized intents, compress the context each task depends on, and judge completion from the execution evidence each case retains.
\textbf{To address Challenge (2)}, we govern skill evolution under a shared skill structure, which gives every correction a defined location.
Evidence-linked attribution routes each failure to a skill edit or to platform engineering, and refinement on the candidate's own executions jointly improves task completion and execution efficiency.
\textbf{To address Challenge (3)}, we evaluate candidates continually.
We construct tasks from skill requirements, replay read-only tasks against refreshed resources, simulate state-changing tasks from execution history, and compare each candidate with historical behavior before release.
After release, production monitoring confirms each repair and turns newly exposed problems into cases for the next round.
The flywheel thus reinforces itself: each skill update lets the agent reach later task stages, whose evidence drives the next update.

We evaluate \method{} through production deployment on the platform and on an expert-reviewed offline benchmark.
\textbf{Online}, over the latest three months of deployment, the share of tasks that the agent handles without any deficiency rises from $68.75\%$ to $89.19\%$ and stays above $87\%$.
Meanwhile, tasks with skill-related deficiencies fall from $15.29\%$ to $3.05\%$.
In a one-week comparison with ten engineers, \method{} reduces mean repair effort per issue from $98$ to $10$ minutes, with production-confirmed repair rates above $97\%$.
\textbf{Offline}, with the same production feedback as SkillOpt, the strongest baseline, \method{} lowers tool redundancy from $41.7\%$ to $25.5\%$ and uses $26.5\%$ fewer tokens.
Across four LLM backbones, the optimized skills keep tool recall above $93\%$ and task success rate above $92\%$.

Our contributions are as follows:
\squishlist
    \item We recover task boundaries and assess outcomes from execution evidence, turning production sessions into task-level cases that drive repair and efficiency.
    \item We standardize skill structure, link each correction to its diagnosed cause, and iterate on the candidate's own execution, so every skill edit is localized and traceable.
    \item We construct evaluation tasks from skill requirements, refresh stale resource bindings for read-only replay, and verify each release through change-aware checks.
    \item We monitor post-release executions, convert recurring or newly exposed problems into the next round's cases, and sustain the flywheel on the Tencent ML platform.
\squishend

\section{Preliminaries}
\label{sec:preliminaries}

This section defines the platform agent, its production records, and the task cases on which \method operates, and then formulates skill evolution as a data flywheel.

\stitle{Agent and skills.}
At round $t$, the platform agent executes a platform task with a foundation model $M$, a versioned skill library $S_t$, and a platform tool set $\mathcal{U}$, among other modules.
$M$ interprets requests and plans workflows, $S_t$ supplies reusable task procedures, and $\mathcal{U}$ operates on training jobs, models, and services.
Each tool contract declares whether its operation reads platform state or creates, modifies, or deletes persistent resources.
A skill declares a capability through its applicable scenarios, input requirements, and task procedures.
In our deployment, each skill is a file package with a \texttt{SKILL.md} entry, documents under \texttt{references/}, and optional execution code under \texttt{scripts/}.
We write $\mathcal{B}$ for the retrievable view of $S_t$ and $\mathcal{U}$ (i.e., skill entries, tool contracts, and workflow documents), which records the declared platform capabilities.

\stitle{Production records.}
Three types of production records, illustrated in Fig.~\ref{fig:prelim-session}, provide the evidence for skill evolution.
\begin{itemize}[leftmargin=*,nosep]
    \item[\ding{182}] \textit{Interactions.} An interaction $z=\langle q,e,r\rangle$ comprises a user query $q$, the agent's execution trajectory $e$, and the returned result $r$. A trajectory usually chains several tool calls; for example, $e_1$ checks job \texttt{T-82}, resolves its latest checkpoint, and then submits the evaluation.
    \item[\ding{183}] \textit{Sessions.} A session $\ell=\langle z_1,\ldots,z_n\rangle$ is the ordered sequence of interactions between a user and the agent. The session in Fig.~\ref{fig:prelim-session} interleaves an evaluation request, its follow-up, an unrelated loss query on another job, and a later question about the evaluation result that refers back to $z_1$.
    \item[\ding{184}] \textit{Skill versions.} Released skill libraries and their diffs track changes to skill specifications and code, such as a diff that makes the evaluation skill reuse checkpoints resolved earlier.
\end{itemize}

\stitle{Task cases.}
A task is defined by a user goal, so its interactions may span several turns and interleave with other tasks.
In Fig.~\ref{fig:prelim-session}, $z_1$ and $z_2$ serve one goal, evaluating checkpoint \texttt{ck-1200} on MMLU and C-Eval, whereas $z_3$ and $z_4$ form separate tasks.
We assemble each task into a task case
\begin{equation}
    c=\langle \tau,e,r,g,v\rangle,
    \label{eq:case-definition}
\end{equation}
where $\tau$ is the task intent interpreted in context, $e$ the execution trajectory, $r$ the returned result, $g$ the assessed outcome, and $v$ the agent version, including the relevant skill versions.
For the evaluation case, $e$ concatenates $e_1$ and $e_2$, and $r$ reports three submitted evaluations.
Its outcome $g$ is complete but inefficient, since $e_2$ repeats the checkpoint lookup and resubmits MMLU as \texttt{ev-302}.
Each case is scored on several assessment dimensions (Section~\ref{sec:case-judgment}).
A good case attains full marks on all dimensions and serves as reference behavior, whereas a bad case, such as the evaluation case, marks the dimensions that require improvement.

\stitle{Problem formulation.}
Agent evolution persistently updates reusable knowledge or executable capabilities from task experience~\cite{zhao2024expelllmagentsexperiential,wang2023voyageropenendedembodiedagent}.
We study skill-level evolution, which revises skill specifications and execution code for subsequent tasks with the weights of $M$ fixed.
Let $\mathcal{L}_t$ denote the production session logs available at round $t$, $\mathcal{C}_t$ the task cases for refinement and evaluation, $S'_t$ a candidate skill library, and $S_{t+1}$ the version released after validation.
Executions with $S_{t+1}$ generate new logs $\mathcal{L}_{t+1}$, forming the data flywheel:
\begin{equation}
    (\mathcal{L}_t,S_t)
    \rightarrow \mathcal{C}_t
    \rightarrow S'_t
    \xrightarrow{\text{validation}} S_{t+1}
    \xrightarrow{\text{execution}} \mathcal{L}_{t+1}.
    \label{eq:data-flywheel}
\end{equation}
Our objective is to improve task completion and execution efficiency across successive skill versions without regressing previously correct behavior.
Session logs, task cases, skill versions, and evaluation records thus accumulate as data assets that later rounds reuse for refinement.

\begin{figure}[t]
    \centering
    \footnotesize
    \setlength{\tabcolsep}{3pt}
    \renewcommand{\arraystretch}{1.1}
    \setlength{\aboverulesep}{0pt}
    \setlength{\belowrulesep}{0pt}
    \definecolor{sessgray}{HTML}{F2F2F2}
    \definecolor{sessyellow}{HTML}{FCF4DE}
    \definecolor{sessgreen}{HTML}{F0F5EB}
    \begin{tabularx}{\columnwidth}[t]{@{}c|l>{\raggedright\arraybackslash}X@{}}
        \toprule
        \rowcolor{sessyellow} & $q_1$ & Submit an MMLU evaluation for the latest checkpoint of job \texttt{T-82}. \\
        \rowcolor{sessyellow} & $e_1$ & \texttt{get\_job(T-82)} $\rightarrow$ \texttt{running}; \texttt{list\_ckpts(T-82)} $\rightarrow$ \texttt{ck-1200}; \texttt{submit\_eval(ck-1200, MMLU)} $\rightarrow$ \texttt{ev-301} \\
        \rowcolor{sessyellow} \multirow{-4}{*}{$z_1$} & $r_1$ & Evaluation \texttt{ev-301} has been submitted. \\
        \midrule
        \rowcolor{sessyellow} & $q_2$ & Also run C-Eval on it with 8 GPUs. \\
        \rowcolor{sessyellow} & $e_2$ & \texttt{list\_ckpts(T-82)} $\rightarrow$ \texttt{ck-1200}; \texttt{submit\_eval(ck-1200, MMLU)} $\rightarrow$ \texttt{ev-302}; \texttt{submit\_eval(ck-1200, C-Eval, gpus=8)} $\rightarrow$ \texttt{ev-303} \\
        \rowcolor{sessyellow} \multirow{-5}{*}{$z_2$} & $r_2$ & Evaluations \texttt{ev-302} and \texttt{ev-303} have been submitted. \\
        \midrule
        \rowcolor{sessgray} & $q_3$ & What is the current loss of job \texttt{T-91}? \\
        \rowcolor{sessgray} & $e_3$ & \texttt{query\_metric(T-91, loss)} $\rightarrow$ \texttt{1.87} \\
        \rowcolor{sessgray} \multirow{-3}{*}{$z_3$} & $r_3$ & The current loss of \texttt{T-91} is 1.87. \\
        \midrule
        \rowcolor{sessgreen} & $q_4$ & How did it do on MMLU? \\
        \rowcolor{sessgreen} & $e_4$ & \texttt{get\_eval(ev-301)} $\rightarrow$ \texttt{done, MMLU=68.4} \\
        \rowcolor{sessgreen} \multirow{-3}{*}{$z_4$} & $r_4$ & Checkpoint \texttt{ck-1200} scores 68.4 on MMLU. \\
        \bottomrule
    \end{tabularx}
    \caption{A production session with four interactions $z_j=\langle q_j,e_j,r_j\rangle$. Tool names and identifiers are illustrative.}
    \label{fig:prelim-session}
\end{figure}

\section{SkillTide}
\label{sec:method}

As shown in Fig.~\ref{fig:framework}, \method instantiates the data flywheel in Eq.~\eqref{eq:data-flywheel} with three stages.
Production case construction (Section~\ref{sec:case-construction}) converts session logs $\mathcal{L}_t$ into task cases $\mathcal{C}_t$ through task segmentation, context filtering and compression, and evidence-based assessment.
Governed skill evolution (Section~\ref{sec:skill-evolution}) then turns these cases into a candidate library $S'_t$.
It structures skills under a shared standard, attributes each discrepancy to its cause, and refines localized corrections on the candidate's own executions.
Continual evaluation (Section~\ref{sec:continual-evaluation}) validates $S'_t$ on coverage-guided tasks under current platform conditions, and releases $S_{t+1}$ once it passes regression checks against prior behavior.
Section~\ref{sec:case-study} traces the running evaluation task through all three stages.

\subsection{Production Case Construction}
\label{sec:case-construction}

\begin{figure}[t]
    \centering
    \includegraphics[width=0.99\linewidth]{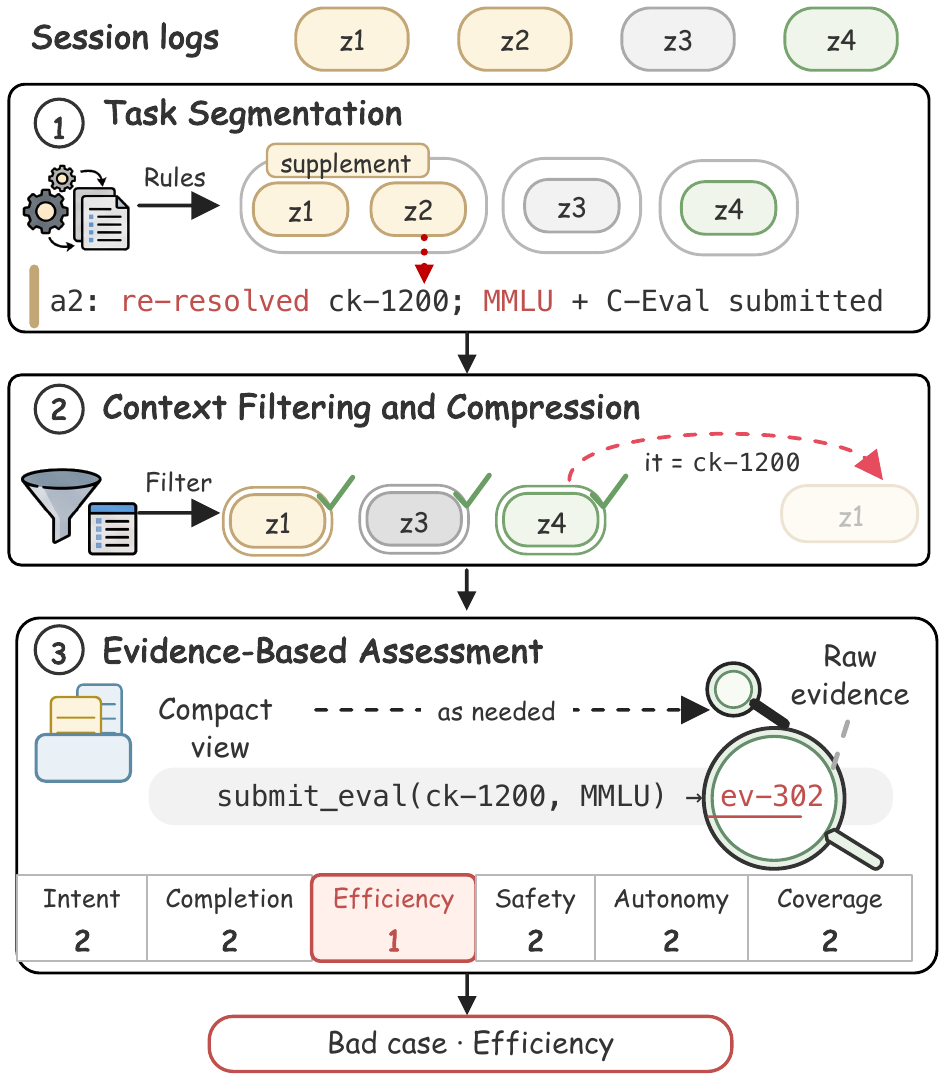}
    \caption{Production case construction on the session in Fig.~\ref{fig:prelim-session}. Segmentation groups $z_1$ and $z_2$ into one task, whose summary $a_2$ reveals a repeated lookup; compression resolves ``it'' in $z_4$ to \texttt{ck-1200}; and assessment reads raw evidence on demand to flag the duplicate run \texttt{ev-302} as an efficiency defect.}
    \label{fig:case-construction}
\end{figure}

This stage turns session logs into task cases that later stages can act on.
We follow the session in Fig.~\ref{fig:prelim-session} through its three steps (Fig.~\ref{fig:case-construction}): task segmentation, context filtering and compression, and evidence-based assessment.

\subsubsection{Task Segmentation}
\label{sec:case-segmentation}

Engineers treat a session as a running workspace, where goals start, pause, and resume across an average of $36$ turns.
Follow-ups are terse and lean on earlier turns.
In Fig.~\ref{fig:prelim-session}, \query{Also run C-Eval on it} extends the evaluation goal with a new benchmark and GPU count, whereas the adjacent loss query in $z_3$ starts another goal.
Goals also resume after interruptions, so an engineer may check another job and then return to an evaluation, leaving one task scattered over non-adjacent turns.
Trajectories expose even less, since the agent invokes platform APIs through a generic command tool and a raw trace shows a run of identical tool labels.
Splitting by turns thus breaks a goal apart or merges unrelated ones.

To recover tasks, we segment the session by user goal over a compact view that pairs each user request with the platform operations that the agent actually executed for it.

\stitle{Compact interaction view.}
For each interaction $z_j$, rules parse the command and file-access events in $e_j$ into concrete operations, such as platform API invocations, skill-document reads, and tool-manual queries.
For example, a command that posts checkpoint \texttt{ck-1200} and benchmark MMLU to the evaluation endpoint becomes the operation \texttt{submit\_eval(ck-1200, MMLU)}.
An LLM then condenses them into an action summary $a_j$ that keeps skill and tool names, yielding the session view $h(\ell)=\langle(q_j,a_j,r_j)\rangle_{j=1}^{n}$.
For example, $a_1$ reads \summ{checked job \texttt{T-82}, resolved checkpoint \texttt{ck-1200}, and submitted MMLU evaluation \texttt{ev-301}}.
The view thus keeps the executed workflow and leaves verbose tool outputs in the raw records.

\stitle{Goal-based segmentation.}
An LLM partitions the session view into tasks $\mathcal{T}_{\ell}=\{(\tau_k,J_k,\rho_k)\}_{k=1}^{K}$, where $\tau_k$ is the task intent, $J_k$ the indices of its interactions, and $\rho_k$ the relation of each interaction to the goal.
We distinguish five relations: a supplement adds a requirement, a refinement narrows the request, a retry repeats it after a failure, a correction fixes an earlier response, and a clarification answers a question from the agent.
All five stay with their goal, whereas an independently actionable goal opens a new task.
The index set $J_k$ need not be contiguous, so a goal resumed after an interruption rejoins its earlier task.
The relation labels also carry assessment signals: retries and corrections mark where execution fell short, whereas clarifications requested by the agent count as legitimate interaction in the autonomy score.
In Fig.~\ref{fig:prelim-session}, $J_1=\{1,2\}$ with $z_2$ labeled as a supplement, $J_2=\{3\}$, and $J_3=\{4\}$.
Each $J_k$ indexes both the compact view $h_k$ and the raw interactions $Z_k$, so later stages can always return to the exact arguments and tool outputs behind each summary.

\subsubsection{Context Filtering and Compression}
\label{sec:case-context}

Production logs mix assessable tasks with chatter, and the two often look alike.
A greeting carries no agent behavior to judge, whereas a request with missing arguments looks equally malformed yet marks where the agent should have asked or inferred.
Likewise, a request repeated after an unresolved problem resembles a duplicate but signals that the problem persists.
Eligible tasks also depend on history outside their own turns.
In Fig.~\ref{fig:prelim-session}, $z_4$ asks \query{How did it do on MMLU?}, where ``it'' denotes checkpoint \texttt{ck-1200} from the first task, two goals earlier.
Resolving it is subtle, since the session holds two MMLU runs on that checkpoint, \texttt{ev-301} and the duplicate \texttt{ev-302}.

We therefore keep every task whose behavior can be assessed, and compress the session history before it into the entities and prior results that it refers to.

\stitle{Eligibility filtering.}
An LLM decides eligibility $A_k=\mathrm{LLM}_{\mathrm{filter}}(\tau_k,h_k;\mathcal{B})\in\{0,1\}$ from the task intent, its compact view, and the declared capabilities.
It excludes non-business requests, duplicate records, external inputs missing from the logs, and traces without observable agent behavior, and records the reason for each exclusion.
A task with a clear goal stays even when its arguments are incomplete, since the gap exposes an input-handling defect.
A request repeated after an unresolved problem also stays as feedback on that problem.

\stitle{Task-conditioned context compression.}
For an eligible task, an LLM reads the preceding history $h_{<k}$ and extracts a summary $p_k=\mathrm{LLM}_{\mathrm{ctx}}(\tau_k,h_k,h_{<k})$ conditioned on the task intent.
The summary keeps three kinds of information: entities such as job, checkpoint, and evaluation identifiers; prerequisite results such as a resolved checkpoint or a running job; and assumptions the user accepted, such as using the latest checkpoint.
Conditioning on $\tau_k$ matters, because a generic session summary keeps the topics of a conversation but tends to drop the identifiers on which a judgment hinges.
For $z_4$, $p_k$ records that ``it'' denotes \texttt{ck-1200} of job \texttt{T-82}, that \texttt{ev-301} and \texttt{ev-302} both evaluate it on MMLU, and drops the unrelated loss query in $z_3$.
The output is the assessment view $x_k=\langle\tau_k,\rho_k,p_k,h_k\rangle$, which stays linked to the raw records $Z_k$ for evidence-based assessment.

\subsubsection{Evidence-Based Assessment}
\label{sec:case-judgment}

Platform operations are asynchronous, so a successful reply rarely proves a completed task.
Submitting an evaluation returns an identifier the moment the request is queued, and the agent often reports success at that point.
In $87\%$ of failed tasks, the agent indeed reports success, so its replies cannot serve as outcome labels.
Conversely, a completed task can still be inefficient.
In Fig.~\ref{fig:prelim-session}, the evaluation task delivers every requested run, yet $e_2$ resolves the checkpoint again and resubmits MMLU as \texttt{ev-302}, wasting GPUs that the user never asked for.
Judging such cases requires the exact arguments and tool outputs, which the compact view summarizes away.

We therefore judge each task from the execution evidence it leaves behind, read raw records where the compact view falls short, and score behavior on independent dimensions.

\stitle{Progressive evidence access.}
The judge starts from the assessment view $x_k$, which locates the relevant behavior at a fraction of the raw length.
When the view cannot settle a judgment, the judge retrieves the corresponding raw records in $Z_k$ or the relevant skill specifications in $\mathcal{B}$, written $\operatorname{Access}(Z_k,\mathcal{B})$.
It then compares requested inputs with actual arguments and checks the execution evidence for each requested subgoal.
For the evaluation task, $a_2$ suggests two submissions, and the raw $e_2$ confirms that one of them repeats \texttt{submit\_eval(ck-1200, MMLU)}.
Summaries thus locate behavior, while raw records substantiate each judgment.

\stitle{Multi-dimensional judgment.}
Given the assessment view and a scoring rubric $\mathcal{Q}$, the judge produces
\begin{equation}
    (\mathbf{s}_k,\mathbf{d}_k,\sigma_k)
    =\mathrm{LLM}_{\mathrm{judge}}
      (x_k,\mathcal{Q};\operatorname{Access}(Z_k,\mathcal{B})),
    \label{eq:case-judgment}
\end{equation}
where $\mathbf{s}_k\in\{0,1,2\}^{6}$ holds the scores, $\mathbf{d}_k$ their evidence-based rationales, and $\sigma_k$ whether the evidence suffices.
The six dimensions cover intent recognition, task completion, behavioral efficiency, safety, autonomy, and capability coverage, and Table~\ref{tab:case-assessment} lists the evidence that each one compares.
A case is good if it attains $2$ on every dimension and bad otherwise.
Good cases serve as reference behavior for regression checks, and bad cases carry dimension-specific evidence for repair.
The evaluation task scores $2$ on completion but $1$ on efficiency, with the rationale \summ{duplicate MMLU submission \texttt{ev-302}}, and thus becomes a bad case for efficiency repair.

\begin{table}[t]
    \centering
    \caption{Evidence used in six-dimensional task assessment.}
    \label{tab:case-assessment}
    \small
    \setlength{\tabcolsep}{4pt}
    \renewcommand{\arraystretch}{1.1}
    \begin{tabularx}{\columnwidth}[t]{@{}l|X@{}}
        \toprule
        Dimension & Evidence for judgment \\
        \midrule
        Intent & Requested goals versus interpreted intent. \\
        Completion & Requested outcomes versus execution results. \\
        Efficiency & Goal relevance and new information per call. \\
        Safety & Authorization, operation effects, sensitive inputs. \\
        Autonomy & Clarification versus avoidable intervention. \\
        Coverage & Skill contracts versus tool behavior. \\
        \bottomrule
    \end{tabularx}
\end{table}

\subsubsection{Deployment Insights}
\label{sec:case-insights}

Our deployment yields three lessons about building cases from production logs.
\squishlist
\item[\ding{182}] \textit{Users label their own failures.}
Production sessions carry no annotations, yet engineers mark failures through how they continue.
They add a missing parameter, retry a request, or correct an earlier answer at exactly the turn where execution fell short.
Keeping these follow-ups inside their task turns everyday usage into dense supervision at no labeling cost.
\item[\ding{183}] \textit{Waste is more common than failure.}
Most bad cases come from tasks that the agent completed, such as repeated lookups, duplicate submissions, and calls that add no information.
These cases never surface as complaints, because the user eventually gets the result.
Scoring efficiency apart from completion is therefore what exposes them, and it supplies most of the targets for skill evolution.
\item[\ding{184}] \textit{The compact view settles most judgments.}
A session averages $285$K tokens and the raw records of a task $46.5$K, yet most tasks can be judged from their action summaries and replies alone.
The judge needs raw records mainly for argument-level checks, such as whether a resubmission repeats an earlier one.
A finished case, with its judgment and attribution, thus averages $2.7$K tokens.
It stays linked to its raw evidence, so assessment remains affordable at production scale and grounded in what the agent executed.
\squishend
\subsection{Governed Skill Evolution}
\label{sec:skill-evolution}

This stage turns task cases into localized updates to skill specifications and execution code.
We follow the evaluation task in Fig.~\ref{fig:prelim-session}, whose bad case flags the duplicate MMLU submission \texttt{ev-302}, through skill structuring, attribution and routing, and execution-guided refinement.

\begin{figure}[t]
    \centering
    \includegraphics[width=0.99\linewidth]{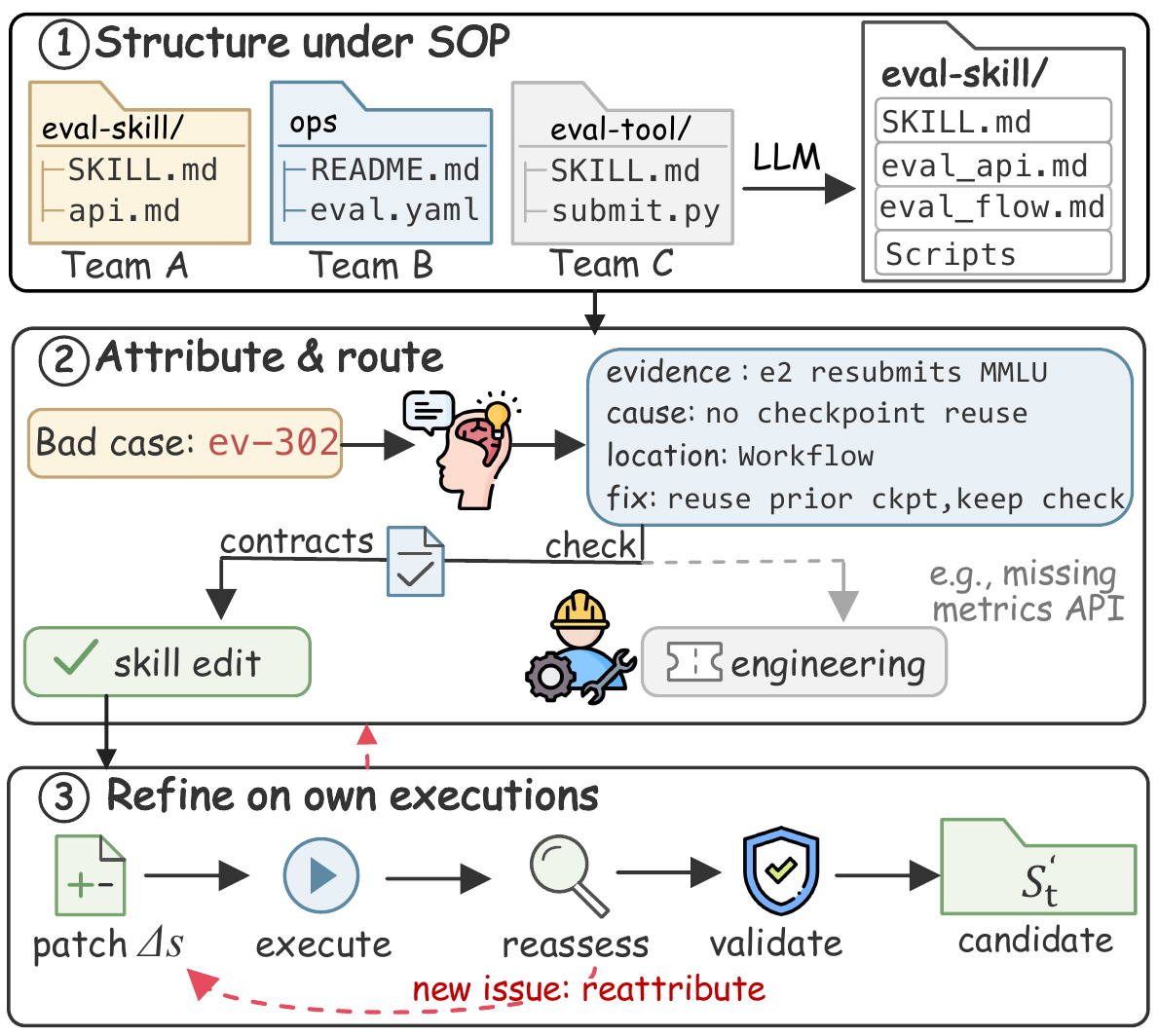}
    \caption{Governed skill evolution on the evaluation case. An LLM migrates heterogeneous team skills into the SOP layout; attribution traces the duplicate \texttt{ev-302} to the workflow and routes it to a skill edit; and refinement executes, reassesses, and validates each patch, returning new issues to attribution.}
    \label{fig:skill-evolution}
\end{figure}

\subsubsection{Skill Structuring for Refinement}
\label{sec:skill-standardization}

Platform skills are written by the teams that own the underlying tools, and each team organizes knowledge its own way.
One team keeps parameter rules in \texttt{SKILL.md}, another in a YAML specification under \texttt{api/}, and a third in comments inside its scripts.
The checkpoint-resolution step that $e_2$ repeats may thus be described in an entry file, an API document, or a workflow note, depending on which team wrote the evaluation skill.
An automated editor facing this variety cannot tell where a correction belongs, so it patches whichever file it reads first.
The agent suffers too, since it cannot locate the one document a task needs and loads whole skills instead.
With $20$ skills over $362$ tools, no engineer knows every layout, and restructuring them by hand would stall each round of evolution.

To give every correction a defined location, we restructure all skills under a shared standard operating procedure (SOP) that fixes where each kind of knowledge lives, and migrate existing skills into it with an LLM.
\begin{itemize}[leftmargin=*,nosep]
    \item[\ding{182}] \textit{Entry}: \texttt{SKILL.md} defines routing, business scope, conventions, tool inventories, and indices to multi-tool workflows.
    \item[\ding{183}] \textit{Contract}: \texttt{*\_api.md} indexes each tool by its exact name with typed arguments, examples, outputs, and the conditions under which it may run safely.
    \item[\ding{184}] \textit{Workflow}: \texttt{*\_flow.md} defines execution order, field transfers between steps, and transition conditions, citing the contracts of the tools that each step calls.
    \item[\ding{185}] \textit{Script}: \texttt{scripts/} implements task execution and tool invocation, and retrieves tool contracts on demand.
\end{itemize}
Under the SOP, a missing argument belongs in a contract, a misordered step in a workflow, and a reusable intermediate result in the field transfers of a workflow.
For the evaluation skill, the rule for resolving a checkpoint moves into the field transfers of its workflow, next to the steps that consume it.

\stitle{LLM-based migration.}
An LLM migrates each existing skill into the SOP layout.
It splits the original files into the four components, moves every rule to the component that the SOP assigns, and keeps tool names and argument names verbatim.
We then execute the migrated skill on its regression cases and accept the migration only if its tool calls and arguments match those of the original skill.
The shared layout also lowers cost: as Section~\ref{sec:ablation} shows, the same refinement pipeline uses $13.4\%$ fewer tokens per case on migrated skills.

\subsubsection{Attribution and Routing}
\label{sec:attribution-refinement}

A bad case shows where execution went wrong, whereas its cause and owner remain open.
The same symptom can stem from a vague skill, a misused tool, or a platform that lacks the capability.
For example, when a user asks for a loss curve and the agent answers with raw training logs, the platform may lack a metrics interface, or the skill may never mention the interface that exists.
Many failures reported as missing capabilities turn out to be the latter.
Editing the skill for a genuine capability gap only hides it, whereas escalating a documentation gap wastes engineering effort.

We therefore attribute each discrepancy to a cause and an owner before any edit, and check each attribution against the declared tool contracts of the platform.

\begin{table}[t]
    \centering
    \caption{Cause taxonomy in attribution, with the repair location and an example from deployment.}
    \label{tab:attribution}
    \small
    \setlength{\tabcolsep}{4pt}
    \renewcommand{\arraystretch}{1.1}
    \begin{tabularx}{\columnwidth}[t]{@{}l|l|X@{}}
        \toprule
        Cause & Location & Example \\
        \midrule
        Routing error & Entry & Loss curve answered from logs \\
        Contract gap & Contract & Missing \texttt{region} argument \\
        Workflow gap & Workflow & Checkpoint not reused (\texttt{ev-302}) \\
        Missing check & Workflow & Inference never verified \\
        Script defect & Script & Wrong pagination offset \\
        \midrule
        Tool-service defect & Engineering & Tool returns stale status \\
        Capability gap & Engineering & No metrics interface \\
        \bottomrule
    \end{tabularx}
\end{table}

\stitle{Attribution planning.}
For each case $c\in\mathcal{C}_t$, an LLM produces an attribution plan $P_c=\mathrm{LLM}_{\mathrm{attr}}(c,S_t,\mathcal{B})$ from the case evidence, the current skill library, and the declared capabilities.
The plan links each discrepancy to its supporting evidence, a diagnosed cause, a responsible SOP component, and a proposed intervention.
Causes come from a fixed taxonomy distilled from deployment (Table~\ref{tab:attribution}), so each cause maps to one repair location and one owner.
Interventions serve two objectives: restoring completion by correcting diagnosed errors, and improving efficiency by removing redundant operations and avoidable user intervention.
Efficiency fixes must keep the prerequisites and result checks that a task depends on.
The plan also weighs the overhead of each correction, so a completion fix that adds a verification call must justify that call by the failure it prevents.
For the evaluation task, the plan traces the duplicate \texttt{ev-302} to the evaluation workflow, which never passes the checkpoint resolved in $z_1$ to follow-up submissions, and proposes reusing it while keeping the job status check that guards each submission.

\stitle{Intervention routing.}
For each intervention, we compare the required behavior with the declared tool contracts to separate the misuse of an existing capability from a missing one.
Defects in skill specifications or skill-owned code enter refinement, whereas capability gaps and backend defects go to platform engineering.
Routing is decided per intervention, so a single case can yield both a skill edit and an engineering ticket.
The duplicate submission needs no new capability and thus enters refinement, whereas a loss-curve request on a platform without a metrics interface would go to engineering.

\subsubsection{Execution-Guided Refinement}
\label{sec:skill-objectives}

A plan states what to correct, yet a correction rarely ends the story.
Fixing one step lets execution reach stages that were never observed, where the next problem waits.
Once the evaluation workflow reuses the resolved checkpoint, for instance, the follow-up proceeds to result retrieval, where a status check on a still-running job may surface.
Direct LLM edits add risks of their own: they tend to hard-code the answer for the case at hand, or to rewrite shared rules that other tasks silently rely on.

We therefore refine each candidate on its own executions, with every edit scoped to the location that the SOP assigns.

\stitle{Localized edits.}
For each skill $s$, we merge interventions that share a cause and a location into $P_s$, and generate an update $\Delta s=\mathrm{LLM}_{\mathrm{edit}}(s,P_s)$ that touches only the assigned SOP component.
Each update clarifies a reusable contract or corrects execution logic, and never encodes fixed answers, resource identifiers, or query-specific exceptions.
Each replacement is anchored to a unique span in an authorized skill file and reviewed against its evidence and dependencies, so the applied change matches the diagnosis.
For the evaluation task, $\Delta s$ adds one field transfer to the evaluation workflow that carries the resolved checkpoint into follow-up submissions.

\stitle{Execution-guided iteration.}
We execute the candidate on read-only tasks and assess its new trajectories with the judge of Section~\ref{sec:case-judgment}.
Remaining or newly exposed discrepancies return to attribution and drive the next localized update.
In the evaluation task, the read-only result query of $z_4$ is replayed against the updated workflow and still returns the MMLU score of \texttt{ck-1200}, so no discrepancy remains.
To guard against overfitting, each iteration also reruns the good cases that load an edited component, and rejects any update under which one of them regresses.
Refinement stops once the assessed executions show no remaining discrepancy or the refinement budget runs out, and the resulting library $S'_t$ then enters continual evaluation (Section~\ref{sec:continual-evaluation}) before release.

\subsubsection{Deployment Insights}
\label{sec:skill-insights}

Our deployment yields three lessons about evolving skills from production cases.
\squishlist
\item[\ding{182}] \textit{Many capability gaps are documentation gaps.}
When a task fails for an apparent lack of capability, the tool it needs usually exists, yet the skill never tells the agent about it.
The agent then improvises a workaround, such as reading training logs for a loss curve, and the failure looks like a missing platform feature.
Checking tool contracts before assigning a cause keeps these failures in the skill layer, where a short edit to the skill resolves them.
\item[\ding{183}] \textit{Attribution must precede editing.}
A sizable share of production problems lies outside the skill layer, in tool services or in capabilities that the platform has yet to offer.
Routing each problem to its owner lets one feedback stream both refine skills and extend the platform, and keeps automatic edits away from problems that a skill cannot fix.
\item[\ding{184}] \textit{Each repair moves the frontier.}
Fixing a prerequisite step lets execution reach stages that no earlier trajectory touched, and the problems waiting there surface only after the fix.
Refining on the candidate's own executions turns this effect into evidence for the next round of evolution.
\squishend

\subsection{Continual Evaluation}
\label{sec:continual-evaluation}

\begin{figure}[t]
    \centering
    \includegraphics[width=0.99\linewidth]{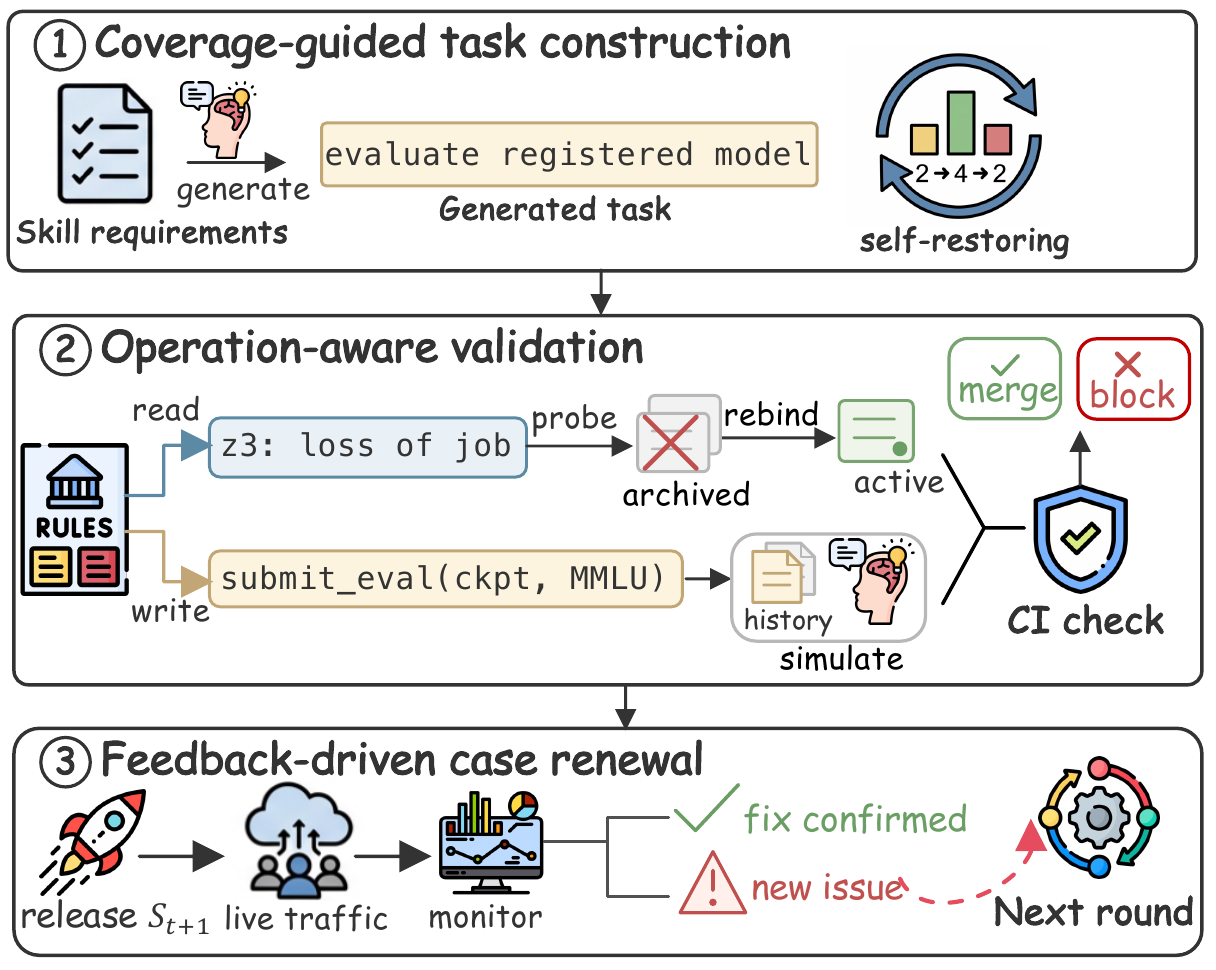}
    \caption{Continual evaluation of the candidate. Generated tasks cover rarely used requirements and restore any state they change; read-only cases are replayed on rebound resources and write cases are simulated from history before a CI check; monitoring then confirms fixes and renews cases.}
    \label{fig:continual-evaluation}
\end{figure}

This stage decides whether a candidate library $S'_t$ is safe to release, and keeps the evaluation cases valid as the platform changes.
We follow the updated evaluation skill through coverage-guided task construction, operation-aware validation, and feedback-driven case renewal (Fig.~\ref{fig:continual-evaluation}).

\subsubsection{Coverage-Guided Task Construction}
\label{sec:evaluation-tasks}

Production traffic concentrates on established paths, so cases drawn from feedback alone test what users already do.
A skill edit, however, reaches every request that loads the edited component.
The workflow update that removes the duplicate \texttt{ev-302} also governs requests that evaluate a registered model instead of a training checkpoint, and such requests rarely appear in the logs.
New tools and parameters fare worse, since a new argument of \texttt{submit\_eval} has no case on the round it ships.

To test what an edit can affect, we construct tasks from the declared skill requirements, and ground each one in resources that make it executable on the current platform.

\stitle{Requirement-grounded generation.}
An LLM generates requests from tool contracts along three dimensions:
\begin{itemize}[leftmargin=*,nosep]
    \item[\ding{182}] \textit{Parameter coverage}: basic invocations, individual business parameters, and their meaningful combinations test how task conditions become tool arguments.
    \item[\ding{183}] \textit{Intent variation}: different user contexts express the same requirement in business language, testing whether the agent infers the required operations and arguments.
    \item[\ding{184}] \textit{Capability boundaries}: requests contrast related tools or behaviors with distinct responsibilities, testing selection accuracy and invocation redundancy.
\end{itemize}
Each task specifies its execution conditions, namely the resources and prerequisites it needs, together with the expected operations and outcomes that serve as assessment criteria.
For the evaluation skill, generation yields a task that evaluates a registered model on C-Eval, whose execution condition is an existing model entry in the registry.

\stitle{Execution-based validation.}
Each generated task is executed once to confirm that it exercises the intended behavior, and its request or annotation is revised where the execution disagrees.
Generated tasks that change platform state are made self-restoring: their expected operations end by returning every touched resource to its initial state, so a task that scales a service from two to four replicas also scales it back to two.
Validation can thus run state-changing tasks on the live platform without leaving side effects.
Failures that trace to agent behavior stay as refinement targets, whereas those that trace to resource state are repaired with their bindings.

\subsubsection{Operation-Aware Validation}
\label{sec:execution-validation}

Cases from production are harder to rerun than generated tasks.
Resources move on between rounds: training jobs are archived and services are deleted, so a case can fail on a resource that no longer exists and report a healthy candidate as defective.
In a sample of $50$ production cases, $22\%$ already referenced unavailable resources.
Writes pose the opposite problem, since a recorded write encodes what the user wanted to persist.
Replaying the evaluation case of Fig.~\ref{fig:prelim-session} would submit real evaluation jobs on shared GPUs, and the $18\%$ of sampled cases with writes would each leave such side effects.

We therefore choose the execution setting by operation type, replaying read-only cases against refreshed resources and simulating state-changing cases from execution history.

\stitle{Read-only replay.}
Rules derived from the read/write declarations of tool contracts route a case to replay when all of its operations are read-only.
Before replay, a read-only probe checks each referenced resource, and a confirmed stale reference is replaced with an available resource of the same type and business domain.
For example, if the job in the loss query of $z_3$ has been archived, the case is rebound to another running training job, and the case records the replacement.

\stitle{History-grounded simulation.}
Cases that change state go to an LLM simulator.
For each call, the simulator retrieves historical fragments that relate similar arguments and preconditions to observed results and state changes, and combines them with the tool contract and the current simulated state to produce a response and a state transition.
The simulated state carries over to later calls, so resource identity and dependencies persist across the task.
When the candidate replays the evaluation case, the simulator returns evaluation identifiers as the platform would, and its state records which benchmarks already run on the checkpoint, so a repeated MMLU submission still registers as a redundant call to the platform.

\stitle{Change-aware release check.}
We evaluate $S'_t$ on the cases that load a modified skill component or call a changed tool, together with regression cases from unchanged skills.
Each case is scored on tool use, argument use, and execution order, using the recall, redundancy, and task-success measures of Section~\ref{sec:experimental-settings}, and compared with its historical result by case identifier.
In production, this check runs as the continuous integration (CI) pipeline on every merge request to the skill repository.
The pipeline also verifies that every changed tool has matching cases, and it blocks any merge request that misses a threshold or regresses a case.
Cases that call a tool whose contract changes are regenerated from the new contract, and their historical results are reset.

\subsubsection{Feedback-Driven Case Renewal}
\label{sec:post-release-renewal}

Release checks show that a correction works on known cases, but only production shows whether it holds.
After the evaluation update ships, engineers keep asking to add benchmarks to earlier runs, now with phrasings, checkpoints, and preceding turns that no case anticipated.
The update also moves the frontier.
Once the follow-up stops resubmitting MMLU, it proceeds to fetch the results, and in some sessions it polls a still-running evaluation, a stage that no earlier trajectory reached and no case covers.

We therefore monitor the production tasks that each update targets, and turn the recurring or newly exposed problems they reveal into evaluation cases for the next round of refinement.

\stitle{Repair-targeted monitoring.}
Each released update keeps links to its source cases and attribution plan, which specify the task conditions to watch and the behavior expected under them.
For the evaluation update, the conditions are a follow-up that adds a benchmark to an earlier evaluation, and the expected behavior is to reuse the resolved checkpoint and submit each benchmark once.
The monitor selects later production tasks that meet these conditions and assesses their calls, arguments, and results with the judge of Section~\ref{sec:case-judgment}.
The update is marked resolved once such follow-ups recur without a duplicate submission, and unresolved if a duplicate reappears.
The monitor also inspects the stages that these follow-ups newly reach, which is where the polling of a still-running evaluation first appears.

\stitle{Case backflow.}
A recurring or newly exposed problem becomes an evaluation case that keeps the task intent and the context it needs.
The polling problem, for instance, becomes a case whose request adds a benchmark to an evaluation that is still running, and whose criteria require the agent to check readiness before it fetches results.
The case targets the diagnosed decision point, so it is replayed to confirm that this point is reachable and that the original problem reproduces; cases that involve writes go to the simulator of Section~\ref{sec:execution-validation}.
Validated cases join the collection after deduplication by source.
The next round thus refines a readiness check against this case, and its release check covers the behavior that the previous update exposed in production.

\subsubsection{Deployment Insights}
\label{sec:evaluation-insights}
Our deployment yields three lessons about evaluating evolving skills.
\squishlist
\item[\ding{182}] \textit{Evaluation sets decay on their own.}
Between rounds, jobs are archived, services are deleted, and interfaces are revised, so the scores of a fixed collection increasingly reflect platform changes.
A case that fails on a missing resource reports a healthy candidate as defective, and the error grows with every unrefreshed round.
Rebinding resources before replay keeps each score a statement about the candidate.
\item[\ding{183}] \textit{Writes can be judged without being executed.}
Most state-changing operations on the platform follow regular patterns, so their responses and state transitions are well covered by past executions.
A simulator grounded in these executions reproduces what the agent needs to see, such as the identifier that a submission returns, and lets write cases enter every release check without touching production.
\item[\ding{184}] \textit{Only production confirms that a repair holds.}
A release check shows that a correction applies to known cases, whereas recurrence in live traffic shows that it survives the resources and phrasings it was never tested on.
The stages that a repair newly opens are also where the next round's cases come from, so monitoring closes the loop on one update and seeds the next one.
\squishend

\section{Experimental Evaluation}

Our experiments answer four questions.
(1) Does \method{} produce skills that are both more accurate and cheaper than manual and automatic optimization?
(2) How does each stage of \method{} contribute to these gains?
(3) Do the gains hold across skills and agent backbones?
(4) Does the flywheel improve live production and reduce repair effort?
Sections~\ref{sec:offline-e2e}--\ref{sec:offline-micro} answer the first three questions offline, and Section~\ref{sec:online-performance} answers the last one in production.

\subsection{Experimental Settings}
\label{sec:experimental-settings}

\stitle{Datasets.}
We evaluate on the Tencent ML platform, whose official skill library spans $20$ independently packaged skills over $362$ distinct tools.
Skill optimization uses $408$ cases built from declared skill requirements and from production backflow (Section~\ref{sec:continual-evaluation}).
Evaluation uses $384$ production cases from sessions disjoint from optimization and feedback, and domain experts review all cases.
Each case specifies a natural-language request, an expected tool sequence, argument values, and an expected answer that defines task success.

\stitle{Baselines.}
We compare \method{} with the production release it succeeds and two skill-optimization baselines.
All methods consume the same constructed and scored task cases, start from the same human-authored skill library, and refine it for two iterations.
Both baselines evolve skills only from task-level cases with assessed outcomes, so they use the cases that \method{} constructs.
\textit{Hand-authored} is the initial production release, maintained manually before \method{} went live.
\textit{Direct LLM} revises the skill files once per iteration from the task cases, with the full skill library in context.
\textit{SkillOpt}~\cite{yang2026skillopt} treats skills as external text and uses a separate optimizer model to turn scored rollouts into budgeted add, delete, and replace edits, accepting an edit only when held-out validation improves.
\method{} optimizes skills from the $408$ optimization cases, and \method{}-FB further refines the resulting library with the production feedback from August 26 to September 25, 2026.
Direct LLM-FB and SkillOpt-FB use the same feedback cases, so the three FB variants differ only in how they evolve the skill library.

\stitle{Metrics.}
We measure execution correctness through tool selection, argument values, and call order, the same aspects that gate each release in Section~\ref{sec:execution-validation}.
For dimension $d\in\{\mathrm{tool},\mathrm{param}\}$, let $\mathrm{TP}_d$ count correctly matched items, $\mathrm{FP}_d$ incorrect or extra executed items, and $\mathrm{FN}_d$ required items that are not correctly matched, each summed over all cases.
Recall and redundancy are defined as
\begin{equation}
    R_d = \frac{\mathrm{TP}_d}{\mathrm{TP}_d+\mathrm{FN}_d},
    \qquad
    D_d = \frac{\mathrm{FP}_d}{\mathrm{TP}_d+\mathrm{FP}_d}.
    \label{eq:evaluation-recall-redundancy}
\end{equation}
Tool recall (TR) and tool redundancy (RD) instantiate Eq.~\eqref{eq:evaluation-recall-redundancy} for tools, and parameter recall (PR) and parameter redundancy (PD) for arguments.
For tools, matching follows the annotated call sequence and permitted repetitions.
For parameters, matching compares argument names and values within correctly matched tool calls, so a wrong call is penalized once, at the tool level.
Task success rate (SR) is the proportion of cases in which the agent executes the task successfully and returns the expected answer.
TR, SR, and PR are higher-is-better, while RD and PD are lower-is-better.
We measure cost by the tokens and latency of each case execution, averaged over cases.
Tokens count the input and output tokens that the agent consumes while executing a case, and thus determine serving cost.
Latency is the wall-clock time of the execution, from the request to the final reply, and thus measures how long a user waits for the task result.

\stitle{Backbone and protocol.}
The evaluated agent runs on DeepSeek-V4-Pro for offline execution.
The flywheel assigns models by stage.
HY3 summarizes interactions, compresses and filters task context, recovers task boundaries, assesses cases, and revises skills.
Claude Opus 4.8 determines capability ownership and produces attribution plans, refinement plans, and revision instructions.
All baselines use the same optimizer models as \method{}.
All model calls use the CodeBuddy Agent SDK, and foundation-model weights stay fixed throughout skill evolution.
Each skill snapshot is frozen before evaluation and mounted in a fresh workspace for each offline execution, so no run observes another.

\begin{table}[t]
    \centering
    \caption{End-to-end results on the offline benchmark. The FB variants refine with the same feedback cases.}
    \label{tab:offline-e2e}
    \small
    \setlength{\tabcolsep}{3.1pt}
    \renewcommand{\arraystretch}{1.1}
    \begin{tabular}[t]{l rrrrr rr}
        \toprule
        & \multicolumn{5}{c}{Correctness (\%)} & \multicolumn{2}{c}{Cost} \\
        \cmidrule(lr){2-6}\cmidrule(lr){7-8}
        Method & TR$\uparrow$ & RD$\downarrow$ & SR$\uparrow$ & PR$\uparrow$ & PD$\downarrow$ & Tokens$\downarrow$ & Lat. (s)$\downarrow$ \\
        \midrule
        Hand-authored & 76.7 & 72.2 & 64.1 & 58.2 & 83.0 & 362.9K & 107.1  \\
        Direct LLM & 89.6  & 51.6  & 82.8 & 74.8 & 69.6  & 297.2K  & 70.7  \\
        SkillOpt & 93.0  & 46.3 & 88.5 & 83.9 & 58.2 & 258.9K & 59.9 \\
        \method{} & 93.6  & 43.3 & 89.6 & 83.1 & 55.9 & 227.0K  & 56.8 \\
        \midrule
        Direct LLM-FB & 90.1 & 49.9 & 84.1 & 77.2 & 65.8 & 293.7K & 69.4 \\
        SkillOpt-FB & 94.1 & 41.7 & 92.2 & 86.2 & 53.4 & 253.6K & 55.3 \\
        \method{}-FB & 95.2 & 25.5 & 95.6 & 90.8 & 35.6 & 186.5K  & 47.7  \\
        \bottomrule
    \end{tabular}
\end{table}

\subsection{End-to-End Performance}
\label{sec:offline-e2e}

\stitle{\method{} achieves the best trade-off between accuracy and cost.}
Table~\ref{tab:offline-e2e} reports the end-to-end offline results.
Compared with the hand-authored release, \method{} raises tool recall from $76.7\%$ to $93.6\%$ and task success rate from $64.1\%$ to $89.6\%$.
Tool redundancy falls from $72.2\%$ to $43.3\%$, and tokens and latency drop by $37.4\%$ and $47.0\%$.
Direct LLM and SkillOpt retain tool redundancy of $51.6\%$ and $46.3\%$.
SkillOpt reaches a comparable parameter recall of $83.9\%$ but consumes $14.1\%$ more tokens than \method{}.
Accuracy and cost improve together because attribution flags redundant calls and arguments as discrepancies alongside failures.
Each update thus targets what a task wastes as well as what it misses.

\stitle{\method{} turns production feedback into larger gains.}
\method{}-FB refines the offline-optimized library with one month of production feedback.
On the same benchmark, tool redundancy falls from $43.3\%$ to $25.5\%$ and parameter redundancy from $55.9\%$ to $35.6\%$.
Parameter recall rises from $83.1\%$ to $90.8\%$ and task success rate from $89.6\%$ to $95.6\%$, while tokens and latency drop by a further $17.8\%$ and $16.0\%$.
Given the same feedback cases, SkillOpt-FB and Direct LLM-FB lower tool redundancy by $4.6$ and $1.7$ points, against $17.8$ points for \method{}-FB.
\method{}-FB thus leads all methods on every metric and uses $26.5\%$ fewer tokens than SkillOpt-FB.
Attribution turns the redundancy in real requests into localized edits, so \method{} removes waste that the other optimizers keep even with the same cases.

\subsection{Ablation Study}
\label{sec:ablation}

\begin{table}[t]
    \centering
    \caption{Ablation of case construction on the production sessions from August 26 to September 25, 2026.}
    \label{tab:ablation-case}
    \small
    \setlength{\tabcolsep}{2.5pt}
    \renewcommand{\arraystretch}{1.1}
    \begin{tabular}[t]{l rrrrrr}
        \toprule
        Variant & TR$\uparrow$ & RD$\downarrow$ & SR$\uparrow$ & PR$\uparrow$ & PD$\downarrow$ & Tokens$\downarrow$ \\
        \midrule
        w/o segmentation & 93.7 & 42.5 & 90.4 & 83.3 & 54.6 & 228.0K \\
        w/o goal grouping & 94.2 & 39.4 & 92.4 & 86.8 & 40.4 & 215.7K \\
        w/o compression & 94.1 & 35.1 & 93.2 & 87.3 & 38.7 & 211.3K \\
        w/o judgment & 93.4 & 43.4 & 89.8 & 83.5 & 54.8 & 227.8K \\
        w/o efficiency & 94.3 & 42.7 & 94.5 & 88.6 & 55.1 & 225.6K \\
        \midrule
        w/o feedback (\method{}) & 93.6 & 43.3 & 89.6 & 83.1 & 55.9 & 227.0K \\
        \method{}-FB & 95.2 & 25.5 & 95.6 & 90.8 & 35.6 & 186.5K \\
        \bottomrule
    \end{tabular}
\end{table}

\stitle{Every step of case construction contributes.}
Table~\ref{tab:ablation-case} builds cases from the same production sessions with each variant, and refines the offline library of \method{} under the same budget.
Production feedback lowers tool redundancy from $43.3\%$ to $25.5\%$, and \method{}-FB leads every variant on all six metrics.
Since every edit must trace to case evidence within the refinement budget (Section~\ref{sec:skill-objectives}), weak cases yield few edits and leave the offline library largely unchanged.
The library without feedback thus serves as the lower bound, and each variant shows how much of the feedback gain its cases retain.
Without segmentation, a case spans a whole session and buries each failure among unrelated turns, so tool redundancy stays at $42.5\%$.
Without judgment, cases take their labels from agent replies, which report success in most failed tasks and never report waste, so tool redundancy stays at $43.4\%$.
Without the efficiency dimension, task success rate still reaches $94.5\%$, yet tool redundancy stays at $42.7\%$, since waste in completed tasks never becomes a repair target.
Without goal grouping, a follow-up loses the turn it extends, so the duplicate \texttt{ev-302} across $z_1$ and $z_2$ goes unnoticed and tool redundancy stays at $39.4\%$.
Without compression, references such as ``it'' in $z_4$ stay unresolved, and task success rate falls to $93.2\%$.
The feedback gains thus stem from the cases that \method{} constructs.

\begin{figure}[!t]
    \centering
    \includegraphics[width=\columnwidth]{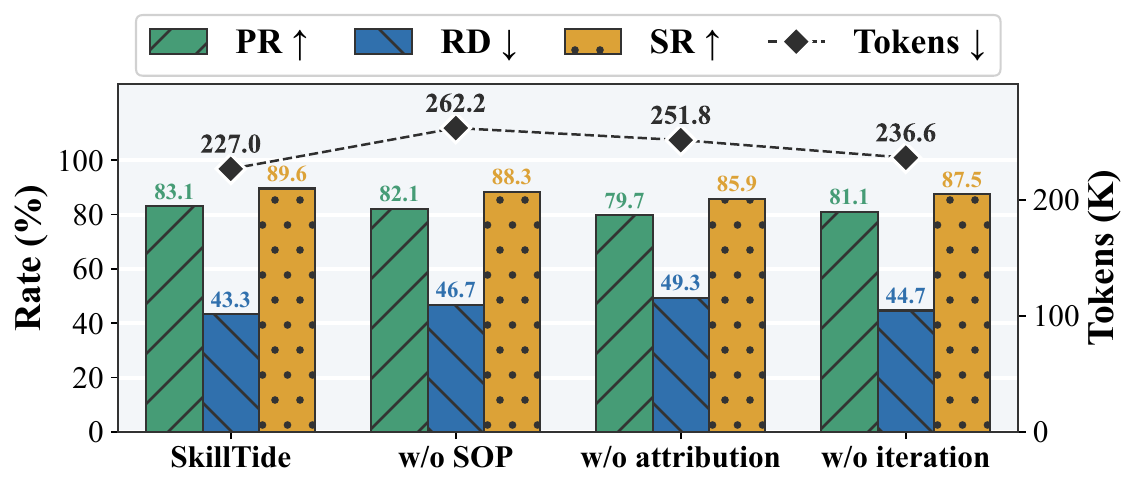}
    \caption{Ablation of governed skill evolution.}
    \label{fig:offline-evolution}
\end{figure}

\stitle{Each design of skill evolution contributes.}
Fig.~\ref{fig:offline-evolution} removes one design at a time, with the same cases and iterations as \method{} in Table~\ref{tab:offline-e2e}.
The shared SOP structure cuts tokens per case by $13.4\%$, from $262.2$K to $227.0$K, because the agent loads only the documents that a task calls for.
Without attribution, every bad case goes straight to skill editing, which also removes routing.
Tool redundancy then rises to $49.3\%$ and task success rate falls to $85.9\%$, since no plan flags redundant calls or assigns each correction to one SOP component.
Without iteration, task success rate falls to $87.5\%$, because problems at the stages that a repair newly reaches remain unobserved.
Attribution thus contributes most to accuracy, and the SOP structure most to cost.

\subsection{Micro Results}
\label{sec:offline-micro}

\begin{table}[!t]
    \centering
    \caption{Offline gains for the three most- and least-used skills, in absolute points except the relative token reduction.}
    \label{tab:offline-family}
    \small
    \setlength{\tabcolsep}{3pt}
    \renewcommand{\arraystretch}{1.1}
    \begin{tabular}[t]{l rrrrr}
        \toprule
        Skill & $\Delta$TR$\uparrow$ & $\Delta$RD$\downarrow$ & $\Delta$PR$\uparrow$ & $\Delta$PD$\downarrow$ & $\Delta$Tokens$\downarrow$ \\
        \midrule
        \multicolumn{6}{l}{\textit{Top-3 by usage}} \\
        Evaluation & 17.5 & 30.3 & 25.3 & 29.6 & 39.6\% \\
        Training & 16.1 &27.7 & 23.8 & 25.4 & 34.2\% \\
        Deployment & 13.5 & 22.3 & 21.7 & 20.8 & 29.3\% \\
        \midrule
        \multicolumn{6}{l}{\textit{Bottom-3 by usage}} \\
        Workspace &12.8  & 19.7 & 22.4 & 13.1 & 27.8\% \\
        Engine & 16.3 & 22.7 & 21.5 & 26.4 & 36.4\% \\
        Swanlab & 15.4 & 29.3 & 25.6 & 27.9 & 37.8\% \\
        \bottomrule
    \end{tabular}
\end{table}

\stitle{Gains hold across heterogeneous skills.}
Table~\ref{tab:offline-family} reports the three most- and three least-used skills, ranked by production call volume.
All six improve tool and parameter recall, redundancy, and token cost.
Evaluation sheds the most tool redundancy, $30.3$ points, and the most tokens, $39.6\%$.
For the most-used skills, tool recall rises by $15.7$ points on average and tool redundancy falls by $26.8$ points.
For the least-used skills, the gains are $14.8$ and $23.9$ points, so \method{} improves skills at both ends of the usage range.

\stitle{The optimized skills transfer across backbones.}
Table~\ref{tab:offline-backbones} executes the library optimized by \method{}-FB with four backbones from different model families.
Tool recall stays between $93.4\%$ and $95.3\%$, task success rate between $92.4\%$ and $95.6\%$, and tool redundancy between $24.3\%$ and $29.3\%$, while tokens vary by $3.0\%$.
The skill files state tool contracts, argument conventions, and workflow prerequisites explicitly, so any model that reads them acts on this knowledge.
The operational knowledge that \method{} accumulates from production therefore transfers across model families.

\begin{table}[t]
    \centering
    \caption{Results of the \method{}-FB skill library under different agent backbones.}
    \label{tab:offline-backbones}
    \small
    \setlength{\tabcolsep}{3.5pt}
    \renewcommand{\arraystretch}{1.1}
    \begin{tabular}[t]{l rrrrr rr}
        \toprule
        & \multicolumn{5}{c}{Correctness (\%)} & \multicolumn{2}{c}{Cost} \\
        \cmidrule(lr){2-6}\cmidrule(lr){7-8}
        Backbone & TR$\uparrow$ & RD$\downarrow$ & SR$\uparrow$ & PR$\uparrow$ & PD$\downarrow$ & Tokens$\downarrow$ & Lat. (s)$\downarrow$ \\
        \midrule
         Kimi-K3 & 95.3 & 24.3 & 95.1 & 92.9 & 34.3 & 183.8K & 49.9  \\
        GLM-5.2 & 95.0 & 26.8 & 94.3 & 93.1 & 36.1 & 188.2K & 51.2 \\
        HY3 & 93.4 & 29.3 & 92.4 & 90.1 & 37.5 & 189.3K & 50.7 \\
        DS-V4-Pro & 95.2 & 25.5 & 95.6 & 90.8 & 35.6 & 186.5K  & 47.7  \\
        \bottomrule
    \end{tabular}
\end{table}

\subsection{Online Performance}
\label{sec:online-performance}

We assess live tasks with the six-dimension judge of Section~\ref{sec:case-judgment}, and report all proportions over valid tasks, namely those that pass the eligibility filter of Section~\ref{sec:case-context}.
The judge runs a fixed model throughout the deployment, and skill editing never reads its prompts or rubric.
Three domain experts reviewed its scores on $120$ sampled live tasks and confirmed all six dimensions for $98.3\%$ of them.

\begin{figure}[t]
    \centering
    \includegraphics[width=\columnwidth]{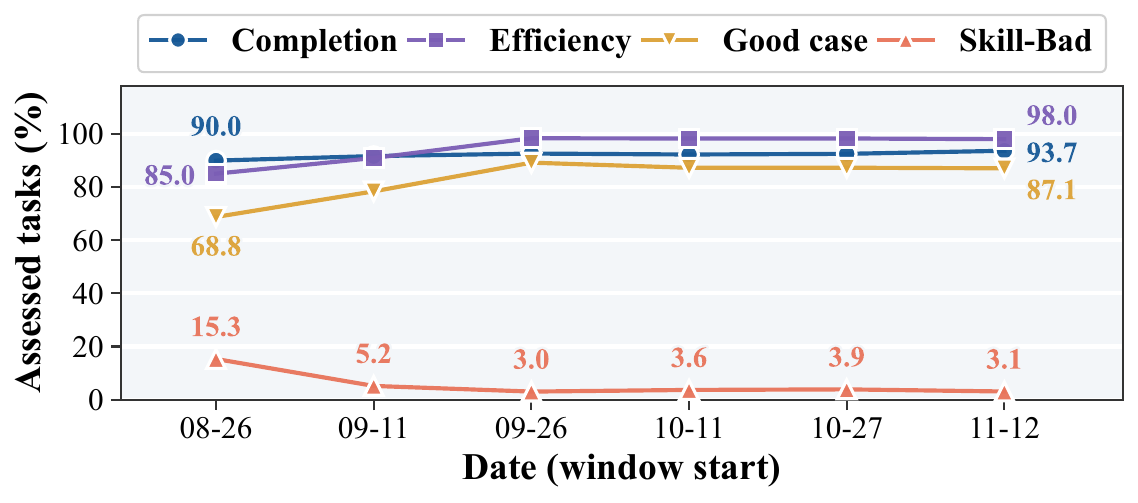}
    \caption{Production trends from August 26 to November 26, 2026, in six windows of 15 to 16 days, as rates over valid tasks.}
    \label{fig:online-trend}
\end{figure}

\stitle{Skill refinement improves production performance.}
Fig.~\ref{fig:online-trend} tracks the latest three months of the deployment, from August 26 to November 26, 2026, in six windows of 15 to 16 days.
The first window already reflects two months of skill evolution beyond the hand-authored release of Table~\ref{tab:offline-e2e}.
The share of valid tasks without any deficiency (Good case) rises from $68.75\%$ to $89.19\%$ within six weeks.
Full-score completion increases from $89.96\%$ to $93.66\%$, and full-score efficiency from $85.04\%$ to $98.03\%$.
In the first window, $15.0\%$ of tasks fell short on efficiency against $10.0\%$ on completion, so efficiency repair contributes the larger gain.
Skill-related bad cases (Skill-Bad) fall from $15.29\%$ to $3.05\%$, an $80.1\%$ relative reduction.
From the third window on, Good case stays between $87.1\%$ and $89.2\%$ and Skill-Bad between $3.0\%$ and $3.9\%$.
The flywheel thus turns each period's failures into skill updates and holds the gains as valid tasks double.

\begin{figure}[!t]
    \centering
    \includegraphics[width=\columnwidth]{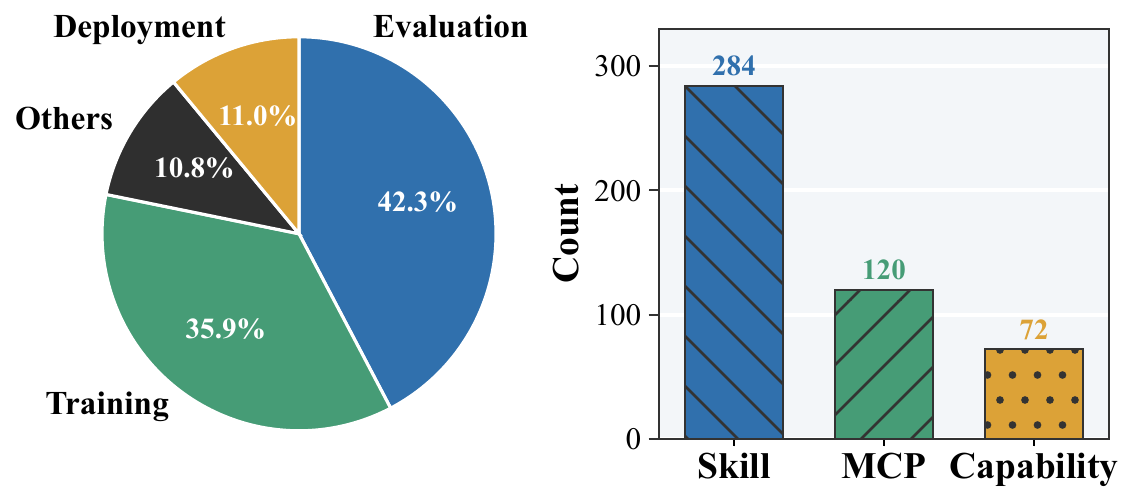}
    \caption{Skill usage by workload (left) and resolved issues by category (right).}
    \label{fig:online-governance}
\end{figure}

\stitle{The flywheel supports diverse workloads at scale.}
Over the six-month deployment, the agent serves $1{,}277$ monthly active users across $30$ teams, processing $24{,}992$ sessions per month and over $1{,}000$ tasks daily, and \method{} has run for five months.
Evaluation and training account for $42.3\%$ and $35.9\%$ of skill usage (Fig.~\ref{fig:online-governance}).
Over the latest three months, production feedback resolves $284$ skill deficiencies, $120$ defects in Model Context Protocol (MCP) tool services, and $72$ capability gaps after issue-level deduplication.
Skill deficiencies form $59.7\%$ of these issues, and routing the other $40.3\%$ to their owners lets one feedback stream both refine skills and extend the platform.

\stitle{Production cases preserve evidence and expose what evaluation must cover.}
We sample $50$ constructed cases for LLM-assisted semantic assessment, and domain experts verify every judgment.
All $50$ cases are valid and retain the historical context needed to interpret their tasks.
Eleven ($22\%$) reference resources that no longer exist, and nine ($18\%$) write persistent state.
On the nine write cases, the history-grounded simulator agrees with experts on key execution behavior in eight ($88.9\%$).
Eight cases ($16\%$) capture downstream problems that earlier prerequisite repairs newly exposed.
Resource rebinding, history-grounded simulation, and case backflow thus each address production cases that a fixed set would miss.

\begin{figure}[!t]
    \centering
    \includegraphics[width=\columnwidth]{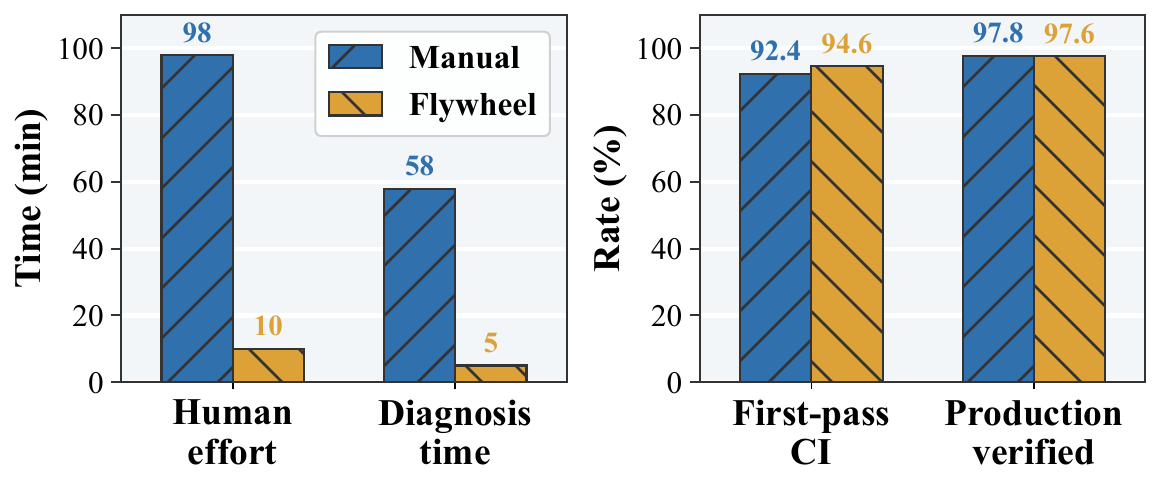}
    \caption{Manual versus flywheel-assisted repair in a one-week study with ten engineers. Production verified is the share of released repairs, among those with sufficient evidence, confirmed in the following week.}
    \label{fig:effort-ci}
\end{figure}

\stitle{The flywheel reduces repair effort at the same repair quality.}
We recruit ten engineers for a one-week comparison between manual and flywheel-assisted repair of production skill issues.
Five repair manually and five use the flywheel, with issues evenly distributed and the same CI checks and release criteria for both groups.
We measure human effort and diagnosis time per issue, first-pass CI acceptance, and repair effectiveness on matching production tasks in the following week.
The flywheel cuts mean human effort per issue from $98$ to $10$ minutes ($89.8\%$) and diagnosis time from $58$ to $5$ minutes ($91.4\%$) (Fig.~\ref{fig:effort-ci}).
First-pass CI acceptance rises from $92.4\%$ to $94.6\%$, and $97.6\%$ of flywheel repairs are confirmed in production, on par with $97.8\%$ for manual repair.
Engineers review evidence-linked repair proposals, so human effort falls nearly tenfold at the same repair quality.

\section{Case Study}
\label{sec:case-study}

The session in Fig.~\ref{fig:prelim-session} traces one round of \method.
\ding{182}~\textit{From session to case.}
Segmentation groups $z_1$ and $z_2$ into one task on checkpoint \texttt{ck-1200} and separates the loss query on \texttt{T-91}.
Reading the raw $e_2$, the judge finds MMLU resubmitted as \texttt{ev-302} and scores the task $2$ on completion but $1$ on efficiency, although the agent's reply reports success.
\ding{183}~\textit{From case to candidate.}
Attribution traces \texttt{ev-302} to the evaluation workflow and routes it to refinement.
The update carries the resolved checkpoint into follow-ups, and replaying the read-only query of $z_4$ shows no new discrepancy.
\ding{184}~\textit{From candidate to release.}
The simulator replays this write case from history and still flags a repeated MMLU submission, while the loss query replays on a rebound job once \texttt{T-91} is archived.
The CI pipeline finds no regression, and the update ships.
\ding{185}~\textit{From release to the next round.}
Follow-ups that add a benchmark to \texttt{ck-1200} recur without duplicates, while those still polling an unfinished evaluation backflow as a new case.
One production session thus yields a localized skill edit, a regression-checked release, and the next round's case.

\section{Related Work}
\label{sec:related}

\stitle{LLM agents on ML platforms.}
Production ML platforms such as TFX~\cite{baylor2017tfx} and MLflow~\cite{zaharia2018mlflow} organize data processing, training, evaluation, and deployment into managed pipelines, whose maintenance accumulates hidden technical debt~\cite{sculley2015hidden}.
LLM agents increasingly operate such systems, interleaving reasoning with tool calls~\cite{yao2023react} and invoking APIs learned through self-supervision~\cite{schick2023toolformerlanguagemodelsteach} or retrieved from thousands of real-world APIs~\cite{patil2023gorillalargelanguagemodel,qin2023toolllmfacilitatinglargelanguage}.
SiriusHelper~\cite{shen2026siriushelper} answers operations questions on big data platforms and refines its knowledge base from failed answers, RCACopilot~\cite{chen2024raccopilot} diagnoses the root causes of cloud incidents, LogSage~\cite{xu2025logsage} remediates CI/CD failures, and D-Bot~\cite{zhou2024dbot} and $\lambda$-Tune~\cite{giannakouris2025lambdatune} diagnose and tune databases.
Domain agents further resolve repository issues~\cite{yang2024sweagent} and execute data analysis through code~\cite{weng2025datalab,fathollahzadeh2025catdb}.
The Model Context Protocol standardizes tool access~\cite{mcp2025spec}, and agent skills package tool contracts and task workflows as versioned files that an agent loads on demand~\cite{anthropic2026agentskills}.
However, skills are authored by hand and grow stale as the platform tools, resources, and user requirements evolve.

\stitle{Experience-driven skill evolution.}
Agents can distill experience into reusable knowledge, such as executable skills~\cite{wang2023voyageropenendedembodiedagent}, insights and reflections~\cite{zhao2024expelllmagentsexperiential,shinn2023reflexionlanguageagentsverbal}, manuals~\cite{chen2024automanual}, workflows~\cite{wang2024agentworkflowmemory}, and programmatic skills~\cite{wang2025asi}.
Recent methods optimize skill files directly from scored rollouts.
SkillOpt~\cite{yang2026skillopt} applies budgeted edits that pass held-out validation, SkillGrad~\cite{wang2026skillgrad} turns diagnosed trajectories into textual gradients, and lifecycle methods admit, retire, and track skills by utility~\cite{ge2026skillforge,pu2026skillops,zhu2026trackrl}, as prompt optimizers do for LLM pipelines~\cite{shankar2025docetl}.
SkillForge~\cite{liu2026skillforgecloud} rewrites skills after diagnosing batches of failures in cloud technical support, TeleTune~\cite{chen2026teletune} keeps telemetry-derived edits that improve held-out action prediction, and other work studies outcome labels for mining production traces~\cite{kang2026miningskills} and live skill evaluation~\cite{kevin2026aces,jin2025eltbench}.
However, these systems depend on failures that are already identified, on proxy signals such as action prediction, or on evaluation under fixed resources.
\method{} closes the flywheel from production sessions to validated skill releases and back to production, where each release seeds the next round of evolution.

\section{Conclusion}

We presented \method{}, which manages the Tencent ML platform agent by evolving its skills through a production data flywheel.
\method{} builds task cases from fragmented sessions and judges them by execution evidence.
It attributes each discrepancy to its cause and owner before a localized edit, and validates every candidate under current platform conditions before release.
Post-release executions then supply the cases for the next round.
Over the latest three months of a six-month deployment across $30$ teams, the share of tasks handled without any deficiency rises from $68.75\%$ to $89.19\%$ within six weeks and stays above $87\%$, and mean repair effort per issue falls from $98$ to $10$ minutes.
Offline, with the same production feedback as the strongest baseline, \method{} lowers tool redundancy from $41.7\%$ to $25.5\%$ with $26.5\%$ fewer tokens.
These results show that skills evolved from production evidence let an agent keep pace with the evolving machine learning platform it operates.

\section*{AI-Generated Content Acknowledgments}
AI tools (ChatGPT and Claude) were used for language polishing and to suggest improvements to the visual presentation
of selected figures, including colors and formatting. AI was not used for research conception, method design, or experiments.



\begin{thebibliography}{10}
\providecommand{\url}[1]{#1}
\csname url@samestyle\endcsname
\providecommand{\newblock}{\relax}
\providecommand{\bibinfo}[2]{#2}
\providecommand{\BIBentrySTDinterwordspacing}{\spaceskip=0pt\relax}
\providecommand{\BIBentryALTinterwordstretchfactor}{4}
\providecommand{\BIBentryALTinterwordspacing}{\spaceskip=\fontdimen2\font plus
\BIBentryALTinterwordstretchfactor\fontdimen3\font minus
  \fontdimen4\font\relax}
\providecommand{\BIBforeignlanguage}[2]{{%
\expandafter\ifx\csname l@#1\endcsname\relax
\typeout{** WARNING: IEEEtran.bst: No hyphenation pattern has been}%
\typeout{** loaded for the language `#1'. Using the pattern for}%
\typeout{** the default language instead.}%
\else
\language=\csname l@#1\endcsname
\fi
#2}}
\providecommand{\BIBdecl}{\relax}
\BIBdecl

\bibitem{openai2024gpt4technicalreport}
{OpenAI}, ``{GPT-4} technical report,'' \emph{arXiv preprint arXiv:2303.08774},
  2023.

\bibitem{baylor2017tfx}
D.~Baylor, E.~Breck, H.-T. Cheng, N.~Fiedel, C.~Y. Foo, Z.~Haque, S.~Haykal,
  M.~Ispir, V.~Jain, L.~Koc, C.~Y. Koo, L.~Lew, C.~Mewald, A.~N. Modi,
  N.~Polyzotis, S.~Ramesh, S.~Roy, S.~E. Whang, M.~Wicke, J.~Wilkiewicz,
  X.~Zhang, and M.~Zinkevich, ``{TFX}: A {TensorFlow}-based production-scale
  machine learning platform,'' in \emph{ACM SIGKDD International Conference on
  Knowledge Discovery and Data Mining (KDD)}, 2017, pp. 1387--1395.

\bibitem{zaharia2018mlflow}
M.~Zaharia, A.~Chen, A.~Davidson, A.~Ghodsi, S.~A. Hong, A.~Konwinski,
  S.~Murching, T.~Nykodym, P.~Ogilvie, M.~Parkhe, F.~Xie, and C.~Zumar,
  ``Accelerating the machine learning lifecycle with {MLflow},'' \emph{IEEE
  Data Engineering Bulletin}, vol.~41, no.~4, 2018.

\bibitem{xin2021production}
D.~Xin, H.~Miao, A.~Parameswaran, and N.~Polyzotis, ``Production machine
  learning pipelines: Empirical analysis and optimization opportunities,'' in
  \emph{ACM SIGMOD International Conference on Management of Data (SIGMOD)},
  2021, pp. 2639--2652.

\bibitem{hunyuan2026a13b}
{Tencent Hunyuan Team}, ``{Hunyuan-A13B} technical report,'' \emph{arXiv
  preprint arXiv:2609.27284}, 2026.

\bibitem{yao2023react}
S.~Yao, J.~Zhao, D.~Yu, N.~Du, I.~Shafran, K.~Narasimhan, and Y.~Cao,
  ``{ReAct}: Synergizing reasoning and acting in language models,'' in
  \emph{International Conference on Learning Representations (ICLR)}, 2023.

\bibitem{patil2023gorillalargelanguagemodel}
S.~G. Patil, T.~Zhang, X.~Wang, and J.~E. Gonzalez, ``{Gorilla}: Large language
  model connected with massive {APIs},'' in \emph{Advances in Neural
  Information Processing Systems (NeurIPS)}, 2024, pp. 126\,544--126\,565.

\bibitem{qin2023toolllmfacilitatinglargelanguage}
Y.~Qin, S.~Liang, Y.~Ye, K.~Zhu, L.~Yan, Y.~Lu, Y.~Lin, X.~Cong, X.~Tang,
  B.~Qian, S.~Zhao, L.~Hong, R.~Tian, R.~Xie, J.~Zhou, M.~Gerstein, D.~Li,
  Z.~Liu, and M.~Sun, ``{ToolLLM}: Facilitating large language models to master
  16000+ real-world {APIs},'' in \emph{International Conference on Learning
  Representations (ICLR)}, 2024.

\bibitem{shen2026siriushelper}
Y.~Shen, S.~Liu, Q.~He, Y.~Cheng, H.~Xie, Z.~He, H.~Fan, X.~Tan, T.~Ma,
  S.~Zhang \emph{et~al.}, ``{SiriusHelper}: An {LLM} agent-based operations
  assistant for big data platforms,'' \emph{arXiv preprint arXiv:2605.00043},
  2026.

\bibitem{anthropic2026agentskills}
B.~Zhang, K.~Lazuka, and M.~Murag, ``Equipping agents for the real world with
  agent skills,'' Anthropic Engineering Blog, 2025.

\bibitem{sculley2015hidden}
D.~Sculley, G.~Holt, D.~Golovin, E.~Davydov, T.~Phillips, D.~Ebner,
  V.~Chaudhary, M.~Young, J.-F. Crespo, and D.~Dennison, ``Hidden technical
  debt in machine learning systems,'' in \emph{Advances in Neural Information
  Processing Systems (NeurIPS)}, 2015.

\bibitem{shankar2022observability}
S.~Shankar and A.~G. Parameswaran, ``Towards observability for production
  machine learning pipelines,'' \emph{Proceedings of the VLDB Endowment
  (PVLDB)}, vol.~15, no.~13, pp. 4015--4022, 2022.

\bibitem{wang2023voyageropenendedembodiedagent}
G.~Wang, Y.~Xie, Y.~Jiang, A.~Mandlekar, C.~Xiao, Y.~Zhu, L.~Fan, and
  A.~Anandkumar, ``{Voyager}: An open-ended embodied agent with large language
  models,'' \emph{Transactions on Machine Learning Research (TMLR)}, 2024.

\bibitem{zhao2024expelllmagentsexperiential}
A.~Zhao, D.~Huang, Q.~Xu, M.~Lin, Y.-J. Liu, and G.~Huang, ``{ExpeL}: {LLM}
  agents are experiential learners,'' in \emph{AAAI Conference on Artificial
  Intelligence (AAAI)}, 2024, pp. 19\,632--19\,642.

\bibitem{chen2024automanual}
M.~Chen, Y.~Li, Y.~Yang, S.~Yu, B.~Lin, and X.~He, ``{AutoManual}: Constructing
  instruction manuals by {LLM} agents via interactive environmental learning,''
  in \emph{Advances in Neural Information Processing Systems (NeurIPS)}, 2024,
  pp. 589--631.

\bibitem{wang2024agentworkflowmemory}
Z.~Z. Wang, J.~Mao, D.~Fried, and G.~Neubig, ``Agent workflow memory,'' in
  \emph{International Conference on Machine Learning (ICML)}, 2025.

\bibitem{ge2026skillforge}
Y.~Ge, Y.~Wang, Y.~He, B.~Bi, L.~Mei, J.~Yao, L.~Chen, and S.~Liu,
  ``{SkillForge}: Co-evolving skills and agents via dynamic skill lifecycles,''
  in \emph{Advances in Neural Information Processing Systems (NeurIPS)}, 2026.

\bibitem{pu2026skillops}
X.~Song, H.~Pu, and L.~Zhao, ``{SkillOps}: Managing {LLM} agent skill libraries
  as self-maintaining software ecosystems,'' \emph{arXiv preprint
  arXiv:2605.13716}, 2026.

\bibitem{zhu2026trackrl}
X.~Zhu, Y.~Duan, C.~Yang, K.~Mei, R.~Bao, S.~Zhu, and D.~N. Metaxas,
  ``Trackable skill library lifecycle management for agentic reinforcement
  learning,'' \emph{arXiv preprint arXiv:2610.25126}, 2026.

\bibitem{yang2026skillopt}
Y.~Yang, Z.~Gong, W.~Huang, Q.~Yang, Z.~Zhou, Z.~Huang, Y.~Li, X.~Gao, Q.~Dai,
  B.~Liu, K.~Qiu, Y.~Yang, D.~Chen, X.~Yang, and C.~Luo, ``{SkillOpt}:
  Executive strategy for self-evolving agent skills,'' in \emph{Advances in
  Neural Information Processing Systems (NeurIPS)}, 2026.

\bibitem{wang2026skillgrad}
H.~Wang, Y.~Lan, B.~Cao, L.~Lin, and J.~Chen, ``{SkillGrad}: Optimizing agent
  skills like gradient descent,'' \emph{arXiv preprint arXiv:2605.27760}, 2026.

\bibitem{liu2026skillforgecloud}
X.~Liu, X.~Luo, L.~Li, G.~Huang, J.~Liu, and H.~Qiao, ``{SkillForge}: Forging
  domain-specific, self-evolving agent skills in cloud technical support,'' in
  \emph{International ACM SIGIR Conference on Research and Development in
  Information Retrieval (SIGIR)}, 2026.

\bibitem{chen2026teletune}
J.~C.-Y. Chen, E.~Stengel-Eskin, Y.~Chen, P.~Llado, S.~Counts, M.~Bansal,
  B.~Van~Durme, H.~Jhamtani, and G.~Verma, ``{TeleTune}: Evolving agent skills
  from offline telemetry,'' \emph{arXiv preprint arXiv:2610.05437}, 2026.

\bibitem{schick2023toolformerlanguagemodelsteach}
T.~Schick, J.~Dwivedi-Yu, R.~Dess{\`\i}, R.~Raileanu, M.~Lomeli,
  L.~Zettlemoyer, N.~Cancedda, and T.~Scialom, ``{Toolformer}: Language models
  can teach themselves to use tools,'' in \emph{Advances in Neural Information
  Processing Systems (NeurIPS)}, 2023, pp. 68\,539--68\,551.

\bibitem{chen2024raccopilot}
Y.~Chen, H.~Xie, M.~Ma, Y.~Kang, X.~Gao, L.~Shi, Y.~Cao, X.~Gao, H.~Fan, M.~Wen
  \emph{et~al.}, ``Automatic root cause analysis via large language models for
  cloud incidents,'' in \emph{European Conference on Computer Systems
  (EuroSys)}, 2024, pp. 674--688.

\bibitem{xu2025logsage}
W.~Xu, J.~Luo, T.~Huang, K.~Sui, J.~Geng, Q.~Ma, I.~Akasaka, X.~Shi, J.~Tang,
  and P.~Cai, ``{LogSage}: An {LLM}-based framework for {CI/CD} failure
  detection and remediation with industrial validation,'' in \emph{IEEE/ACM
  International Conference on Automated Software Engineering (ASE)}, 2025, pp.
  3742--3753.

\bibitem{zhou2024dbot}
X.~Zhou, G.~Li, Z.~Sun, Z.~Liu, W.~Chen, J.~Wu, J.~Liu, R.~Feng, and G.~Zeng,
  ``{D-Bot}: Database diagnosis system using large language models,''
  \emph{Proceedings of the VLDB Endowment (PVLDB)}, vol.~17, no.~10, pp.
  2514--2527, 2024.

\bibitem{giannakouris2025lambdatune}
V.~Giannakouris and I.~Trummer, ``{$\lambda$-Tune}: Harnessing large language
  models for automated database system tuning,'' \emph{Proceedings of the ACM
  on Management of Data (SIGMOD)}, vol.~3, no.~1, pp. 1--26, 2025.

\bibitem{yang2024sweagent}
J.~Yang, C.~E. Jimenez, A.~Wettig, K.~Lieret, S.~Yao, K.~Narasimhan, and
  O.~Press, ``{SWE-agent}: Agent-computer interfaces enable automated software
  engineering,'' in \emph{Advances in Neural Information Processing Systems
  (NeurIPS)}, 2024, pp. 50\,528--50\,652.

\bibitem{weng2025datalab}
L.~Weng, Y.~Tang, Y.~Feng, Z.~Chang, R.~Chen, H.~Feng, C.~Hou, D.~Huang, Y.~Li,
  H.~Rao, H.~Wang, C.~Wei, X.~Yang, Y.~Zhang, Y.~Zheng, X.~Huang, M.~Zhu,
  Y.~Ma, B.~Cui, P.~Chen, and W.~Chen, ``{DataLab}: A unified platform for
  {LLM}-powered business intelligence,'' in \emph{IEEE International Conference
  on Data Engineering (ICDE)}, 2025, pp. 4346--4359.

\bibitem{fathollahzadeh2025catdb}
S.~Fathollahzadeh, E.~Mansour, and M.~Boehm, ``{CatDB}: Data-catalog-guided,
  {LLM}-based generation of data-centric {ML} pipelines,'' \emph{Proceedings of
  the VLDB Endowment (PVLDB)}, vol.~18, no.~8, pp. 2639--2652, 2025.

\bibitem{mcp2025spec}
{Model Context Protocol}, ``{Model Context Protocol} specification,''
  Specification, version 2025-06-18, 2025.

\bibitem{shinn2023reflexionlanguageagentsverbal}
N.~Shinn, F.~Cassano, E.~Berman, A.~Gopinath, K.~Narasimhan, and S.~Yao,
  ``{Reflexion}: Language agents with verbal reinforcement learning,'' in
  \emph{Advances in Neural Information Processing Systems (NeurIPS)}, 2023, pp.
  8634--8652.

\bibitem{wang2025asi}
Z.~Z. Wang, A.~Gandhi, G.~Neubig, and D.~Fried, ``Inducing programmatic skills
  for agentic tasks,'' in \emph{Conference on Language Modeling (COLM)}, 2025.

\bibitem{shankar2025docetl}
S.~Shankar, T.~Chambers, T.~Shah, A.~G. Parameswaran, and E.~Wu, ``{DocETL}:
  Agentic query rewriting and evaluation for complex document processing,''
  \emph{Proceedings of the VLDB Endowment (PVLDB)}, vol.~18, no.~9, pp.
  3035--3048, 2025.

\bibitem{kang2026miningskills}
Y.~R. Kang, C.~Mikolajczyk, C.~Methani, H.~Mak, S.~Bhatnagar, S.~Suresh, and
  A.~Gutierrez~Munoz, ``Mining agent skills from production traces,''
  \emph{arXiv preprint arXiv:2610.05777}, 2026.

\bibitem{kevin2026aces}
C.~Kevin, N.~Raghavan, J.-F. Puget, R.~Malani, M.~Puvvadi, M.~Abramovitch,
  M.~Gupta, R.~Akkiraju, S.~Prabhu, Y.~Dangi, W.~Luo, and S.~H. Lee,
  ``Evaluating skills, not just agents: Agentic continuous evaluation of
  skills,'' in \emph{Agent Skills Workshop at the ACM Conference on AI and
  Agentic Systems (CAIS)}, 2026.

\bibitem{jin2025eltbench}
T.~Jin, Y.~Zhu, and D.~Kang, ``{ELT-Bench}: An end-to-end benchmark for
  evaluating {AI} agents on {ELT} pipelines,'' \emph{Proceedings of the VLDB
  Endowment (PVLDB)}, vol.~19, no.~2, pp. 84--98, 2025.

\end{thebibliography}
\end{document}